\documentclass{article}
\usepackage{iclr2027_conference,times}

\usepackage{amsmath,amsfonts,bm}

\def\eqref#1{equation~\ref{#1}}

\def\1{\bm{1}}

\DeclareMathAlphabet{\mathsfit}{\encodingdefault}{\sfdefault}{m}{sl}
\SetMathAlphabet{\mathsfit}{bold}{\encodingdefault}{\sfdefault}{bx}{n}

\usepackage{hyperref}
\usepackage{url}
\usepackage{graphicx}
\usepackage{booktabs,pifont}
\usepackage{multirow}
\usepackage{xcolor}

\iclrfinalcopy
\hypersetup{
  hidelinks,
  pdftitle={EvUBody: Resolving Kinematic Ambiguity in Event-Assisted Joint Upper-Body and Hand Reconstruction},
  pdfauthor={Xiaopeng Lin, Aobotao Dai, Ruoqi Yang, Shijie Lian, Bin Yu, Zhaolong Shen, Weiming Zhang, Zhirui Zhang, Kai Chen, Zeke Xie, Bojun Cheng}
}
\title{\centering
  EvUBody: Resolving Kinematic Ambiguity\\
  in Event-Assisted Joint Upper-Body\\
  and Hand Reconstruction}
\newcommand{\affnum}[1]{\kern.6pt\raisebox{.55ex}{\normalfont\fontsize{7.5}{8}\selectfont #1}}
\newcommand{\cofirst}{\kern.6pt\raisebox{.24ex}{\normalfont\fontsize{9}{10}\selectfont *}}
\newcommand{\cocorr}{\kern1pt\raisebox{.53ex}{\normalfont\fontsize{9}{10}\selectfont\ding{41}}}
\author{\parbox[t]{\dimexpr\textwidth-2\tabcolsep\relax}{%
  \centering\bfseries
  Xiaopeng Lin\affnum{1,2}\cofirst\quad Aobotao Dai\affnum{1,2}\cofirst\quad Ruoqi Yang\affnum{3,4,5}\cofirst\quad Shijie Lian\affnum{3,4,6}\\[3pt]
  Bin Yu\affnum{3,4,7}\quad Zhaolong Shen\affnum{3,4,5}\quad Weiming Zhang\affnum{1}\quad Zhirui Zhang\affnum{2}\\[3pt]
  Kai Chen\affnum{3,4,2}\cocorr\quad Zeke Xie\affnum{1}\quad Bojun Cheng\affnum{1}\cocorr\\[6pt]
  \normalfont\fontsize{8.5}{11}\selectfont
  \affnum{1}\,The Hong Kong University of Science and Technology (Guangzhou)\quad
  \affnum{2}\,DeepCybo\\[1pt]
  \affnum{3}\,Zhongguancun Academy\quad
  \affnum{4}\,Zhongguancun Institute of Artificial Intelligence\\[1pt]
  \affnum{5}\,Beihang University\quad
  \affnum{6}\,Huazhong University of Science and Technology\quad
  \affnum{7}\,Harbin Institute of Technology\\[5pt]
  \small\cofirst\,Equal contribution\qquad
  \cocorr\,Corresponding authors\\[2pt]
  This work was conducted at DeepCybo.
}}

\begin{document}
\maketitle
\vspace{-12pt}
\lhead{Accepted at ICLR 2027}
\begin{abstract}
Extracting precise human manipulation trajectories from video is critical for scaling embodied robot learning. While sparse RGB frames frequently miss high-frequency kinematics and suffer from motion blur, event streams have emerged as a powerful modality to capture asynchronous dynamic changes. However, existing event-based paradigms are overwhelmingly restricted to isolated hand motion, failing to account for the macro upper-body movements that induce complex, ambiguous event patterns across the hand during real-world manipulation. A joint upper-body and hand representation is therefore important for capturing coordinated manipulation motion, yet it has been severely bottlenecked by a fundamental data collection conflict: obtaining precise, continuous 3D joint annotations typically requires invasive wearable sensors or dense optical markers, which destroy the natural visual appearance of the human and suffer from severe occlusion during hand-object interaction. Furthermore, merging separated body and hand tracking systems introduces persistent spatial discontinuities at the wrist. To solve this, we introduce EvUBody, the first comprehensive dataset and benchmark that successfully balances natural RGB-Event visual observation with high-fidelity, spatially aligned 3D kinematic references for the coupled arm-and-hand system. Comprising both simulated and real-world subsets, EvUBody enables our proposed causal reconstruction framework, which fuses sparse RGB spatial anchors with continuous event streams via joint spatio-temporal modeling. Experiments demonstrate the effectiveness of our framework for joint upper-body and hand reconstruction. Under the sparse-RGB protocol, incorporating events reduces overall reconstruction error relative to an RGB-only baseline on both the simulated and real-world subsets. Project details and videos are {\urlstyle{same}\mbox{demonstrated in \url{https://xplin13.github.io/EvUBody/}}}.
\end{abstract}

\section{Introduction}
\label{sec:introduction}
Human demonstrations offer a rich source of manipulation experience for embodied learning, motivating approaches that learn robot policies and vision--language--action models from human videos~\citep{lepert2026phantomtrainingrobotsrobots,yang2025egovlalearningvisionlanguageactionmodels}. For tabletop manipulation, finger articulation alone is insufficient to characterize how an action is executed: arm movements transport the hands, wrist poses determine their placement and orientation, and finger joints enable precise grasping and manipulation. Coarse body skeletons omit these fine-grained details, while hand-local representations do not fully describe how the hands are positioned and coordinated with the upper limbs throughout an operation~\citep{huang2024intercap}. Faithful reconstruction therefore calls for a joint representation of upper-body and articulated two-hand motion, preserving the coordinated trajectory from reaching and grasping to sustained manipulation.

\begin{figure}[!ht]
\centering
\includegraphics[width=\linewidth]{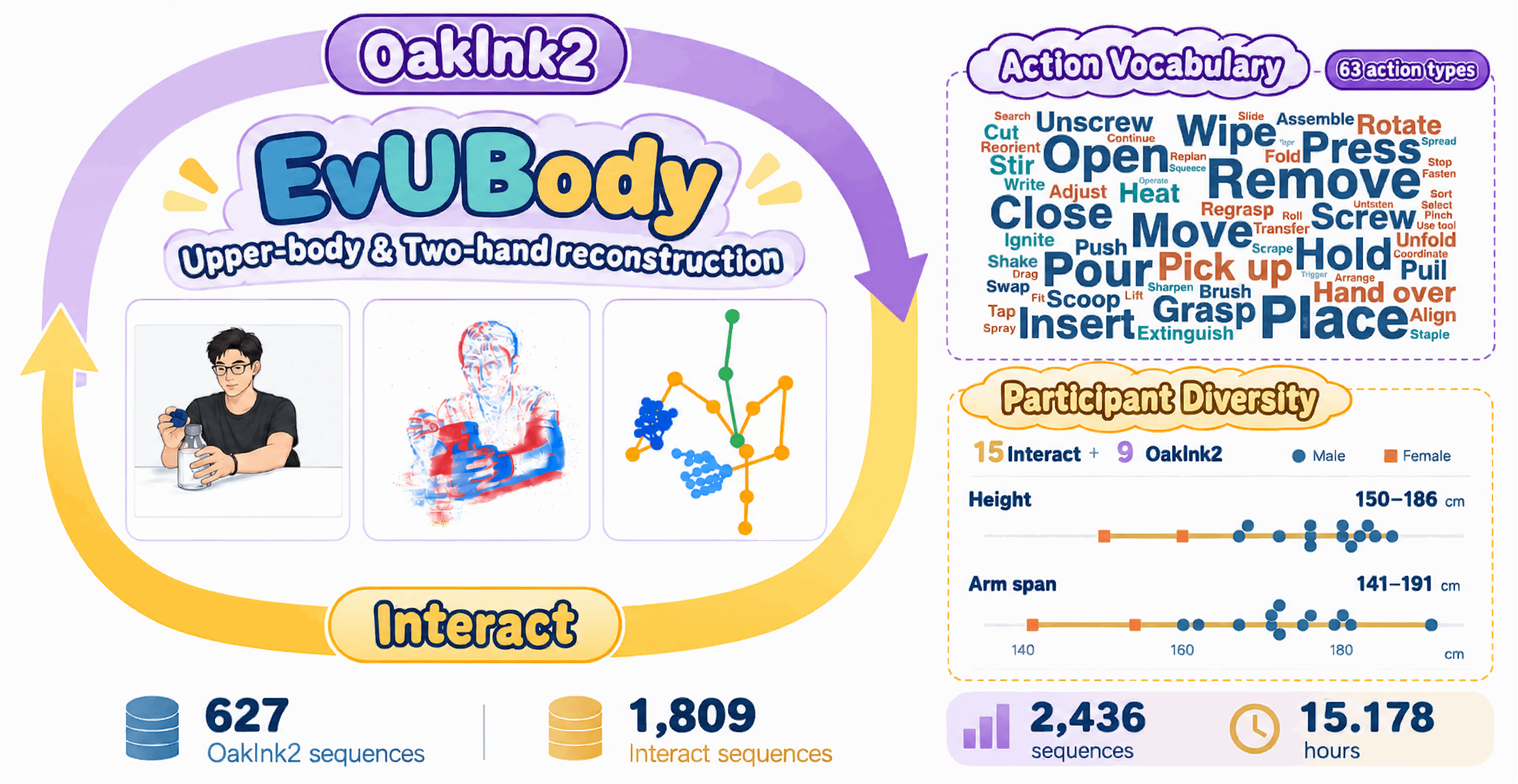}
\caption{Overview of EvUBody, a dataset and benchmark for joint upper-body and two-hand reconstruction from sparse RGB and event streams. EvUBody combines 627 EvUBody-OakInk2 sequences augmented with simulated events and 1,809 EvUBody-Interact sequences captured with real RGB–event sensors and multiview markerless reference annotations, totaling 2,436 sequences and 15.178 hours. The two subsets, OakInk2 and Interact, include 9 and 15 participants, respectively. The central examples illustrate RGB appearance, event observations, and the target body–hand representation. The right panels summarize a vocabulary of 63 manipulation actions and participant diversity, with reported heights of 150–186 cm and arm spans of 141–191 cm.}
\label{fig:teaserfigure}
\end{figure}

Acquiring reference data for such coordinated motion is itself challenging. The difficulty lies in obtaining detailed, temporally continuous, and spatially consistent annotations while preserving the appearance of uninstrumented manipulation. Capture suits and data gloves alter visible body and hand appearance, while combining tracking devices requires calibration and registration of their coordinate systems, as illustrated by DexCap~\citep{wang2024dexcap}. Marker-based optical capture faces a different difficulty: occlusion during close interactions can cause missing tracks or ambiguous marker identities, increasing manual cleanup. These limitations and the associated post-processing burden are documented in MAMMA~\citep{cuevas2026mamma}. Together, they make it costly to acquire jointly annotated body--hand trajectories throughout complete operations while retaining natural body and hand appearance.

Obtaining reference trajectories, however, does not eliminate the difficulty of recovering them from limited visual observations. Sparse RGB frames capture only selected moments, so similar observed poses can be consistent with different intermediate trajectories. Brief finger adjustments or reversals of wrist motion may consequently remain unobserved. Low-light imaging introduces a further trade-off: shorter exposures reduce the available signal, whereas longer exposures can increase motion blur~\citep{kim2024realworldeventguidedlowlightvideo}. Temporal models can use motion priors to infer plausible transitions, but a plausible trajectory need not match the executed action. The central challenge is therefore missing or degraded motion evidence, rather than merely an insufficient output frame rate.

Event cameras offer complementary observations within these intervals. They asynchronously record timestamped changes in log intensity with fine temporal resolution and high dynamic range. RGB provides appearance and spatial context, whereas events constrain when and where visible changes occur between frames. Events are not direct measurements of 3D motion, however: regions with little intensity change provide few events, while illumination changes can generate responses unrelated to subject motion~\citep{gallego2020eventbasedvisionsurvey}. Existing resources address complementary aspects of this problem. OakInk2 and EgoDex provide annotated manipulation recordings~\citep{zhan2024oakink2datasetbimanualhandsobject,hoque2026egodexlearningdexterousmanipulation}; event-based work explores RGB--event hand reconstruction, motion capture, and robotic action prediction~\citep{jiang2024complementingeventstreamsrgb,wu2026flashcapmillisecondaccuratehumanmotion,zhai2026evlaeventaugmentedvisionlanguageactionmodel}. Studying event assistance at the level of complete manipulation demonstrations requires RGB--event observations paired with joint upper-body and detailed two-hand reference trajectories, together with an evaluation protocol designed for this setting.

We introduce \textbf{EvUBody}, a dataset and benchmark for RGB--event reconstruction of coordinated upper-body and articulated two-hand motion. \textbf{EvUBody-OakInk2} augments existing manipulation recordings with simulated events, while \textbf{EvUBody-Interact} provides newly captured tabletop manipulation from 15 participants under normal and low-light conditions. The real capture inventory contains 1,809 video sequences totaling approximately 5.88 hours and covers 120 tasks in 12 categories. A MAMMA-based multi-view pipeline~\citep{cuevas2026mamma} generates joint 3D reference annotations independently of the DVSync reconstruction inputs. Task metadata and sequence-level language descriptions retain semantic context alongside motion; they are not model inputs. Capture statistics and annotation validation are distinguished in Section~\ref{sec:datasets}.

Using EvUBody, we study offline reconstruction under causal input constraints: each target pose uses only RGB observations at or before that timestamp and events preceding it. Our model combines \emph{RGB-anchored hand regions}, quality-conditioned cross-modal fusion, and joint-level spatiotemporal modeling. Predictions follow the native 30\,Hz RGB-aligned annotation timeline. This inference constraint is distinct from the offline procedures used to generate simulated events and multi-view reference annotations.

We evaluate reconstruction on EvUBody-OakInk2 and EvUBody-Interact under simulated-event and real-sensor conditions, assessing body and hand poses according to each method's supported outputs. Further experiments on EvUBody-OakInk2 use an independently trained RGB-only baseline, architectural variants, and RGB exposure perturbations to examine the contributions of event information and model design. Separate evaluation at timestamps without current RGB observations, together with interval displacement error, characterizes inter-frame motion recovery. The results support the complementary value of events for reconstructing coordinated body--hand motion from sparse RGB observations.

Our contributions are threefold:
\begin{itemize}
\item \textbf{EvUBody: Joint Motion Data with Natural Appearance.} We introduce EvUBody, a dataset and benchmark for event-assisted upper-body and hand motion reconstruction. Its simulated and real-world subsets pair RGB--event observations with joint 3D reference trajectories, using markerless multiview capture for real recordings to preserve natural appearance and avoid registering separate body and hand tracking systems.
\item \textbf{Causal Body--Hand Reconstruction.} We propose a causal framework that jointly models upper-body motion and hand articulation. RGB-anchored hand regions, quality-conditioned cross-modal fusion, and joint-level spatiotemporal modeling integrate sparse appearance observations with intervening events to reconstruct coordinated motion.
\item \textbf{Targeted Evaluation of Inter-Frame Reconstruction.} We establish a temporally constrained protocol that separately evaluates timestamps without current RGB observations. Comparisons with an independently trained RGB-only baseline and evaluations under RGB exposure perturbations quantify the contribution of events to pose accuracy and inter-frame motion recovery.
\end{itemize}

\section{Related Work}
\label{sec:related_work}
\paragraph{Manipulation data and joint motion capture.}
Human videos support imitation learning and VLA pretraining through shared representations, action supervision, and human--robot transfer~\citep{egomimic,yang2025egovlalearningvisionlanguageactionmodels,vitra,egopi,humantransfer}. PhysBrain and Human-as-Humanoid further connect human observations to embodied supervision and humanoid actions~\citep{physbrain,humanashumanoid}. For motion data, OakInk2 and EgoDex associate manipulation recordings with articulated trajectories and language~\citep{zhan2024oakink2datasetbimanualhandsobject,hoque2026egodexlearningdexterousmanipulation}. InterCap addresses joint human--object capture, DexCap uses wearable tracking for dexterous demonstrations, and MAMMA provides markerless multi-view reconstruction~\citep{huang2024intercap,wang2024dexcap,cuevas2026mamma}. EvUBody adds simulated and recorded events to the study of coordinated upper-body and two-hand motion; MAMMA supplies real-data reference annotations rather than our reconstruction algorithm.

\paragraph{RGB body--hand reconstruction.}
Image-based methods recover hand detail and expressive body pose through local representations and cross-part fusion~\citep{hamer,expose,pymafx,hand4wholepp}. Video methods incorporate temporal context, motion priors, and geometric constraints to improve consistency or recover global trajectories~\citep{vibe,wham,gvhmr}. These techniques provide spatial and temporal foundations for reconstruction, but motion between retained images remains constrained by the available RGB observations. We study whether interval events improve agreement with reference motion under explicitly restricted image access.

\paragraph{Event and RGB--event reconstruction.}
Event-based methods address body pose, single hands, and interacting hands~\citep{scarpellini2021lifting,eventhpe,eventhands,evhandpose,ev2hands}. EvRGBHand fuses real RGB--event recordings for hand reconstruction, while EVT studies body reconstruction with simulated events~\citep{jiang2024complementingeventstreamsrgb,evt}. RELI11D includes multiple sensing modalities, and its LEIR baseline additionally uses LiDAR~\citep{reli11d}. These settings differ in output anatomy, sensor inputs, and temporal access. EvUBody brings sparse RGB observations, event streams, joint reconstruction of the upper body and fine-grained articulation of both hands, and inter-frame evaluation into a unified benchmark.

\section{EvUBody: RGB--Event Upper-Body and Hand Motion}
\label{sec:datasets}
\paragraph{Complementary data sources.}
EvUBody organizes two sources around joint upper-body and articulated two-hand reconstruction (Figure~\ref{fig:teaserfigure}). EvUBody-OakInk2 reuses existing manipulation videos and motion annotations to construct simulated events. EvUBody-Interact records real sensor observations alongside a separate multi-view reference-annotation system. The former supports controlled reconstruction experiments; the latter provides captured data for studying sensor and annotation effects beyond video simulation.

\paragraph{Video-derived events.}
We use the allocentric top view of OakInk2~\citep{zhan2024oakink2datasetbimanualhandsobject}, deriving the body--hand representation from its released SMPL-X/MANO annotations. Events are generated with v2e~\citep{hu2021v2evideoframesrealistic} and SuperSloMo from the complete source RGB sequence before restricting the images visible to the reconstruction model. Thus, simulation uses hidden source frames and may use subsequent frames for interpolation: its events are not independent physical observations of inter-frame motion. Supervision remains at the original RGB-aligned 30\,Hz timestamps. Appendix~\ref{app:event} specifies simulation parameters and temporal mapping.

\paragraph{Real tabletop capture.}
EvUBody-Interact records 15 participants performing 120 tasks across 12 categories under normal and low-light conditions. Tasks span object transport, precision grasping, tool use, bimanual assembly, handover, constrained manipulation, and failure recovery. Specifications define objects, action order, variants, and completion criteria. Participant metadata include age, height, arm span, hand length, and handedness. All sequences include task metadata and language descriptions that provide semantic context. The capture inventory totals 21,151.93 seconds. Sequence durations and the participant-disjoint split are detailed in Appendix~\ref{app:data}.

\paragraph{Multi-view reference annotation.}
Eight RealSense D435i RGB views drive a MAMMA-based pipeline~\citep{cuevas2026mamma}: human masks and dense point predictions support cross-view association, triangulation, and sequence-level SMPL-X fitting. DVSync APS RGB and DVS events are excluded from pose fitting; APS projection is a separate visualization step. Multi-view RGB and exported poses use a software-aligned nominal 30\,Hz timeline, without hardware exposure triggering. Reference fitting uses whole-sequence information, whereas the reconstruction model obeys causal input constraints. The original MAMMA evaluation reports a 0.862\,mm difference in mean held-out-marker reconstruction error between MAMMA and Vicon-based MoSh++ fits~\citep{cuevas2026mamma}, rather than an absolute joint-position error. Our independent optical motion-capture validation yields 3.4\,mm root-aligned MPJPE over all 57 upper-body and hand joints. Appendix~\ref{app:data} provides our validation protocol and error analysis, together with calibration and temporal alignment details.

\section{Method}
\label{sec:method}
\subsection{Problem Formulation}
\begin{figure}[t]
\centering
\includegraphics[width=\linewidth]{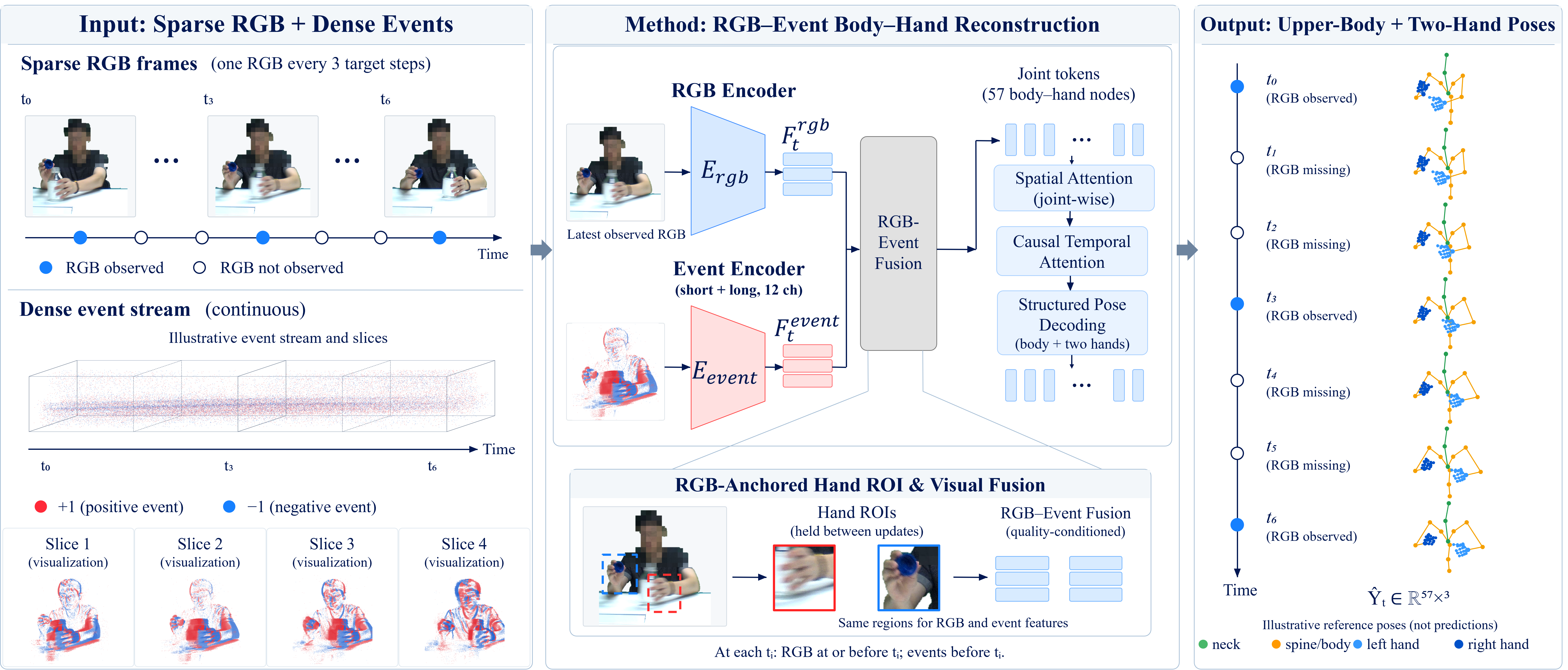}
\caption{Overview of causal RGB--event reconstruction. The latest available RGB observation anchors hand regions, which are held until the next RGB update and shared by RGB and event feature sampling. Short- and long-window event features undergo quality-conditioned fusion with RGB features. Joint-wise spatial attention, causal temporal attention, and structured decoding recover upper-body and two-hand poses at every target timestamp. The one-in-three RGB pattern illustrates the experimental protocol; event slices and reference skeletons illustrate the inputs and target representation, not model predictions.}
\label{fig:network}
\end{figure}

We reconstruct upper-body and articulated two-hand motion offline under causal observation access. Let $\{\tau_t\}_{t=0}^{T-1}$ be target timestamps, $\mathcal R$ the retained RGB indices, and $\mathcal E=\{(\mathbf x_i,u_i,p_i)\}_i$ the events, with location $\mathbf x_i$, time $u_i$, and polarity $p_i$. Given camera intrinsics $K$, the model predicts
\begin{equation}
\widehat Y_t=f_\theta\bigl(\{I_r:r\in\mathcal R,\ r\le t\},\mathcal E_{<\tau_t},K\bigr)\in\mathbb R^{57\times3}.
\label{eq:formulation}
\end{equation}
The representation contains 15 body nodes and 21 nodes per hand. In the EvUBody benchmark, coordinates are metric 3D positions in the input RGB camera frame, and targets follow the native 30\,Hz RGB-aligned timeline. Language is annotation metadata, not an input. Figure~\ref{fig:network} summarizes three stages: encoding the latest available RGB observation and preceding events, fusing global and RGB-anchored hand features, and decoding 57 joint tokens through spatial and causal temporal attention. The structured output combines upper-body position with wrist-relative hand articulation.

\subsection{RGB Anchors and Event Features}
At each retained image, a coarse RGB path followed by spatial refinement produces a predicted skeleton $P_r^R$ and appearance features. A ViT-H/16 encoder supplies final patch features, which are adapted to multiple spatial scales for our 2.5D refinement head. The head refines the coarse pose using camera intrinsics. The most recent prediction, indexed by $a(t)=\max\{r\in\mathcal R:r\le t\}$, anchors subsequent reconstruction. Historical RGB pose differences remain motion priors for temporal modeling; they do not move the sampling regions. Feature adaptation is detailed in Appendix~\ref{app:implementation}.

Short and long event windows represent recent and accumulated brightness changes. Each window contains four count channels (two time bins and two polarities) and two last-event time surfaces, giving 12 channels in total. A global encoder captures scene-level changes; local encoders preserve hand detail. All windows exclude the target timestamp, and empty inputs are explicitly masked. Exact boundaries, normalization, and the event-generation model are given in Appendix~\ref{app:event}.

\subsection{RGB-Anchored Hand Regions and Fusion}
For each hand, projected joints from the latest retained RGB prediction determine a square primary region and a larger concentric context region. Both remain fixed until the next RGB update. RGB features and primary event features are sampled from the same primary region, while the expanded region provides additional event context. Sampling uses these predicted regions, with no ground-truth boxes or motion-based relocation at inference. An RGB-driven auxiliary localization branch remains supervised, and its confidence enters the fusion conditions; its predicted center and scale do not determine the actual crop. Appendix~\ref{app:implementation} specifies the region geometry and auxiliary supervision.

Global and hand features undergo separate quality-conditioned fusion. Local correlations predict bounded offsets for resampling RGB features $R$ into $\widetilde R$. Channel and spatial gates combine these features with events $E$:
\begin{equation}
F^{\mathrm{fuse}}=R+m_E\,\psi_f\bigl([G_R\odot\widetilde R,\ G_E\odot E]\bigr).
\label{eq:fusion}
\end{equation}
The gates depend on visual features and brightness statistics, observation age, event presence, and region confidence. The mask $m_E$ suppresses the event residual for empty inputs. The RGB residual preserves appearance information, while bounded resampling accommodates local feature misalignment.

\subsection{Joint-Level Reconstruction and Learning}
RGB pose projections guide body and hand token aggregation. Tokens encode joint identity, reference position, normalized historical pose differences, and observation timing. Spatial attention first models relationships across the 57 nodes; causal temporal attention then aggregates each node's current and past states. A body decoder predicts a residual from the RGB anchor, while a shared hand Transformer refines wrist-relative articulation:
\begin{equation}
\widehat B_t=P^R_{a(t),B}+\Delta B_t,\qquad
\widehat Y_{t,h,j}=\widehat B_{t,w(h)}+\widehat H_{t,h,j},\quad
\widehat H_{t,h,0}=\mathbf0.
\label{eq:structured_decoding}
\end{equation}
Here $w(h)$ denotes the corresponding body wrist. This representation gives body and hand wrist nodes identical coordinates by construction, while allowing local articulation to be learned separately from global placement.

All parameters are jointly optimized with absolute pose, wrist-relative hand, interval displacement, and adjacent displacement supervision:
\begin{equation}
\mathcal L=\mathcal L_{\mathrm{abs}}+\lambda_h\mathcal L_{\mathrm{hand}}
+\lambda_i\mathcal L_{\mathrm{interval}}+\lambda_\Delta\mathcal L_{\mathrm{increment}}+\mathcal L_{\mathrm{aux}}.
\label{eq:objective}
\end{equation}
The motion terms match reference displacement rather than penalizing motion magnitude. Auxiliary terms supervise coarse hand predictions, the RGB branch, hand bone lengths, and localization. Validity and clip-ownership masks exclude invalid nodes and duplicated context supervision. Appendix~\ref{app:implementation} gives the weights, normalization, and training settings.

\section{Experiments}
\label{sec:experiments}

\subsection{Datasets and Compared Methods}
\begin{figure}[t]
    \centering
    \includegraphics[width=0.8\linewidth]{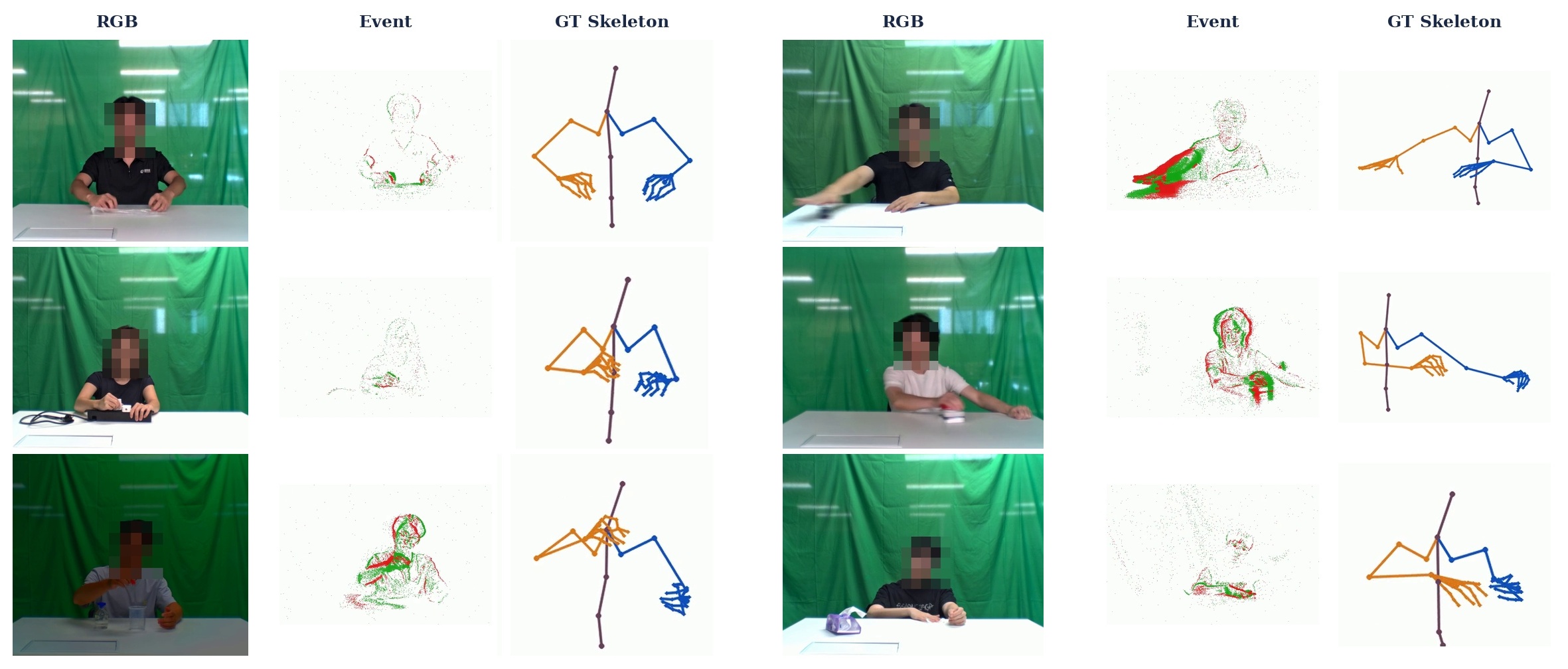}
    \caption{Examples from EvUBody-Interact. RGB images, event visualizations, and corresponding reference skeletons illustrate tabletop manipulation by different participants.}
    \label{fig:interact_examples_main}
\end{figure}

We evaluate on EvUBody-OakInk2 and EvUBody-Interact, the simulated-event and captured tabletop manipulation subsets of EvUBody. The benchmark targets upper-body joints and articulated hand joints. Its two sources distinguish reconstruction with video-derived events from reconstruction with recorded sensor events. EvUBody-Interact covers 120 tasks in 12 categories, including object transport, precision grasping, tool use, bimanual assembly, handover, constrained manipulation, and failure recovery. Figure~\ref{fig:interact_examples_main} presents examples from EvUBody-Interact.

We group baselines by their actual visual inputs and anatomical outputs. EvRGBHand~\citep{jiang2024complementingeventstreamsrgb} uses RGB and events for hand reconstruction. EventHands~\citep{eventhands} and Ev2Hands~\citep{ev2hands} use events to reconstruct hands, whereas LME~\citep{scarpellini2021lifting} estimates body joints without articulated fingers. AiOS~\citep{sun2024aios}, SMPLest-X~\citep{yin2025smplest}, SAM-Body4D~\citep{gao2025sambody4d}, Hand4Whole++~\citep{hand4wholepp}, PEAR~\citep{wu2026pear}, and GEM-X~\citep{genmo2025} use RGB images or videos and provide both body and hand outputs. The evaluated region for each method is specified in Table~\ref{tab:baseline_scope}. Among these baselines, none jointly reconstructs both regions using RGB and events. EvUBody and our model address this combination through a paired benchmark and reconstruction framework.

\begin{table}[t]
\centering
\caption{Input modalities, output coverage, and reconstruction errors on EvUBody. The evaluated region is specified for each row. Full and hand results are compared separately.}
\label{tab:baseline_scope}
\small
\setlength{\tabcolsep}{0.8pt}
\renewcommand{\arraystretch}{1.12}
\newcommand{\yes}{\textcolor{green!45!black}{\ding{51}}}
\newcommand{\no}{\textcolor{red!75!black}{\ding{55}}}
\begin{tabular*}{\linewidth}{@{\extracolsep{\fill}}lcccccrrrr@{}}
\toprule
& \multicolumn{2}{c}{Input} & \multicolumn{2}{c}{Output} & & \multicolumn{2}{c}{EvUBody-OakInk2} & \multicolumn{2}{c}{EvUBody-Interact} \\
\cmidrule(lr){2-3}\cmidrule(lr){4-5}\cmidrule(lr){7-8}\cmidrule(l){9-10}
Method & RGB & Ev. & B & H & Eval. & M$\downarrow$ & PA$\downarrow$ & M$\downarrow$ & PA$\downarrow$ \\
\midrule
EvRGBHand~\citep{jiang2024complementingeventstreamsrgb} & \yes & \yes & \no & \yes & Hands & 46.92 & 14.42 & 67.02 & 10.73 \\
Ev2Hands~\citep{ev2hands} & \no & \yes & \no & \yes & Hands & 37.87 & 9.78 & 130.83 & 12.73  \\
EventHands~\citep{eventhands} & \no & \yes & \no & \yes & Hands & 28.28 & \textbf{7.88} & 105.39 & 10.91 \\
\midrule
LME~\citep{scarpellini2021lifting} & \no & \yes & \yes & \no & Body & 45.97 & 27.38 & 99.01 & 51.03  \\
\midrule
AiOS~\citep{sun2024aios} & \yes & \no & \yes & \yes & Full & 38.21 & 15.73 & 39.18 & \textbf{20.53} \\
SMPLest-X~\citep{yin2025smplest} & \yes & \no & \yes & \yes & Full & 21.22 & \textbf{12.12} & 42.79 & 20.70 \\
SAM-Body4D$^{v}$~\citep{gao2025sambody4d} & \yes & \no & \yes & \yes & Full & 103.79 & 47.39 & 163.75 & 48.25 \\
Hand4Whole++~\citep{hand4wholepp} & \yes & \no & \yes & \yes & Full & 100.41 & 46.18 & 53.16 & 27.79 \\
PEAR~\citep{wu2026pear} & \yes & \no & \yes & \yes & Full & 72.55 & 31.88 & 81.51 & 30.30 \\
GEM-X$^{v}$~\citep{genmo2025} & \yes & \no & \yes & \yes & Full & 46.18 & 31.04 & 53.61 & 32.37 \\
\midrule
\textbf{Ours} & \yes & \yes & \no & \yes & Hands & \textbf{20.21} & 12.84 & \textbf{36.36} & \textbf{7.89} \\
\textbf{Ours} & \yes & \yes & \yes & \yes & Full & \textbf{20.97} & 13.57 & \textbf{37.81} & 22.22 \\
\bottomrule
\end{tabular*}
\par\smallskip
\parbox{\linewidth}{\footnotesize Ev.: events; B/H: body/hand output; Eval.: evaluated region, Full means Body plus Hands; $v$: RGB video. M/PA: MPJPE/PA-MPJPE (mm); lower is better. Bold indicates the lowest error for each metric within each evaluated region and subset. It should be noted that SAM-Body4D is originally training-free and we did not finetune it during evaluation. To clarify, on EvUBody-OakInk2, LME uses the original 13-joint body model and is evaluated on body joints only. On EvUBody-Interact, we extend its marginal-heatmap prediction heads to jointly predict 57 body–hand nodes, initializing compatible parameters from the body model and training the adapted network using events only.}
\end{table}

\subsection{Baseline Adaptation and Evaluation}
We adapt trainable baseline components on both subsets using official implementations and training recipes, retaining each method's input modality and configuration. Table~\ref{tab:baseline_scope} reports MPJPE and PA-MPJPE separately for the indicated hand and full regions; computational budgets are method-specific. Both are measured in millimeters. To clarify, training and evaluation are performed separately on the OakInk2 and Interact subsets.

For hand reconstruction, our method achieves the lowest MPJPE on both subsets, with errors of 20.21\,mm on EvUBody-OakInk2 and 36.36\,mm on EvUBody-Interact. These results correspond to reductions of 28.5\% and 45.7\% relative
to the strongest baseline on each subset, respectively.
On EvUBody-Interact, our method also achieves the lowest PA-MPJPE of 7.89\,mm, compared with 10.73\,mm for the best baseline. 

For body plus hands reconstruction, our method obtains the lowest MPJPE on both subsets, reaching 20.97\,mm on EvUBody-OakInk2 and 37.81\,mm on EvUBody-Interact, compared with the best baseline results of 21.22\,mm and 39.18\,mm, respectively. For PA-MPJPE, AiOS performs best on EvUBody-Interact with 20.53\,mm, compared with our 22.22\,mm. SMPLest-X performs best on EvUBody-OakInk2 with 12.12\,mm, compared with our 13.57\,mm. Overall, our method achieves the lowest MPJPE across the evaluated groups on both subsets and the lowest hand PA-MPJPE on EvUBody-Interact within the hand-evaluation group.

\begin{figure}[t]
    \centering
    \includegraphics[width=1.0\linewidth]{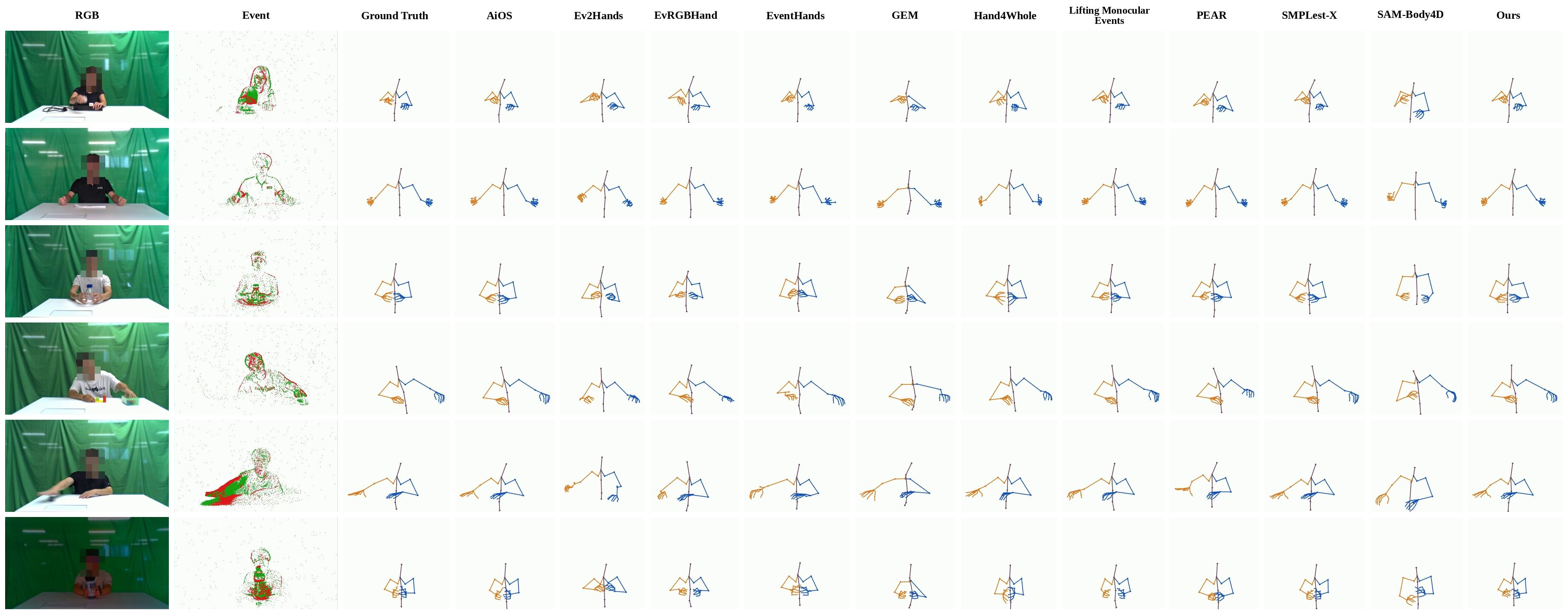}
    \caption{Qualitative comparison of skeleton reconstruction. RGB images and event visualizations are shown alongside reference skeletons and predictions from selected baseline methods. Additional comparisons are provided in the appendix.}
    \label{fig:5-benchmarkSkeleton}
\end{figure}

Together, these results demonstrate consistently lower MPJPE across both hand and body plus hands reconstruction on the two EvUBody subsets, simulated and recorded event settings.
Figure~\ref{fig:5-benchmarkSkeleton} complements these quantitative results with qualitative comparisons of our predictions and selected baselines against reference skeletons. Additional visualizations are provided in
Appendix~\ref{app:visualization}.

\subsection{Implementation Details}
We jointly train the RGB--event model using a ViT-H/16 spatial encoder, dual-window event features, and causal temporal attention. The EvUBody-OakInk2 configuration uses AdamW with learning rates of $10^{-5}$ for the encoder and $10^{-4}$ for the remaining parameters. Input resolutions, architecture settings, optimization schedules, and hardware details are provided in Appendix~\ref{app:implementation}.

\paragraph{Sparse observations and exposure.}
The sparse-observation protocol retains approximately one in three RGB frames, rotates training phases across epochs, and fixes evaluation to phase zero. Supervision covers all original RGB-aligned timestamps. Each update averages normal, underexposed, and overexposed RGB conditions; events and annotations remain fixed. This augmentation is distinct from the recorded normal/low-light conditions in EvUBody-Interact.

\subsection{Ablation Study}
\label{sec:ablation}
We compare the full model with an RGB-only baseline and four architectural variants on the EvUBody-OakInk2 validation split and and EvUBody-Interact test split. Configurations in OakInk2 are trained for 40 epochs. Configurations in Interact are trained for 30 epochs. All are trained with seed 42 under the $k=3$ sparse-RGB protocol. Table~\ref{tab:ablation_main} evaluates the 57-node body--hand representation at withheld-RGB timestamps under normal exposure (EV0). Appendix~\ref{app:ablation_protocol} specifies the evaluated configurations, including their region-selection policies, and the alignment protocol.

\begin{table}[htbp]
\centering\small
\setlength{\tabcolsep}{3pt}
\caption{Overall reconstruction at withheld-RGB timestamps under EV0 ($k=3$) on EvUBody-OakInk2 validation and EvUBody-Interact test. MPJPE and PA-MPJPE cover the 57-node representation and are in mm; lower is better. Bold marks the lowest error and underline marks the second-lowest error within each dataset and metric.}
\label{tab:ablation_main}
\begin{tabular*}{\linewidth}{@{\extracolsep{\fill}}lrrrr@{}}
\toprule
\multirow{2}{*}{Configuration}
& \multicolumn{2}{c}{EvUBody-OakInk2}
& \multicolumn{2}{c}{EvUBody-Interact} \\
\cmidrule(lr){2-3}\cmidrule(l){4-5}
& MPJPE $\downarrow$
& PA-MPJPE $\downarrow$
& MPJPE $\downarrow$
& PA-MPJPE $\downarrow$ \\
\midrule
RGB only & 23.40 & 14.53 & 41.79 & 25.54 \\
Without global events & \underline{22.16} & \underline{13.59} & 39.68 & 23.38 \\
Without hand events & 22.24 & 13.73 & 39.39 & 24.20 \\
Concatenation fusion & 23.09 & 13.94 & 39.10 & 24.53 \\
Without hand refinement & 22.46 & 13.76 & \textbf{38.57} & \underline{23.11} \\
\midrule
Full model & \textbf{20.97} & \textbf{13.57} & \underline{38.68} & \textbf{22.72} \\
\bottomrule
\end{tabular*}
\end{table}

\paragraph{Event representations and fusion.}
\leavevmode{}On EvUBody-OakInk2, the full model attains 20.97\,mm MPJPE and 13.57\,mm PA-MPJPE, respectively 10.38\% and 6.61\% lower than the RGB-only baseline (23.40\,mm and 14.53\,mm). The variants without global or hand event features have higher errors than the full model on both metrics. Concatenation fusion gives 23.09\,mm and 13.94\,mm. Body, left-hand, and right-hand MPJPE decrease by 9.61\%, 10.00\%, and 11.42\%, respectively, relative to RGB only (Table~\ref{tab:ablation_regions}). On EvUBody-Interact, the full model reduces overall MPJPE from 41.79 to 38.68\,mm and PA-MPJPE from 25.54 to 22.72\,mm, improvements of 7.44\% and 11.04\%. It has the lowest PA-MPJPE, while the variant without hand refinement has slightly lower MPJPE (38.57\,mm). The full model lowers body and right-hand MPJPE relative to RGB only.

\paragraph{Hand refinement.}
\leavevmode{}On EvUBody-OakInk2, the full model has independently aligned left- and right-hand PA-MPJPE of 5.91\,mm and 6.11\,mm, respectively 0.28\,mm and 0.22\,mm lower than the variant without hand refinement (6.19\,mm and 6.33\,mm; Table~\ref{tab:ablation_regions}). On EvUBody-Interact, refinement lowers left-hand PA-MPJPE from 7.90 to 7.68\,mm but increases right-hand PA-MPJPE from 7.85 to 8.15\,mm. These measurements remove each hand's global similarity transform and do not measure absolute hand placement.

\begin{table}[!htbp]
\centering\small
\setlength{\tabcolsep}{3pt}
\caption{Regional errors at withheld-RGB timestamps under EV0 ($k=3$) on (a) EvUBody-OakInk2 validation and (b) EvUBody-Interact test. Body, Left, and Right are absolute MPJPE for 15 body nodes and 21 nodes per hand; Left PA and Right PA independently align each hand. Errors are in mm; bold marks the lowest error and underline marks the second-lowest error in each column within each dataset.}
\label{tab:ablation_regions}
\textbf{(a) EvUBody-OakInk2}\par\smallskip
\begin{tabular*}{\linewidth}{@{\extracolsep{\fill}}lrrrrr@{}}
\toprule
Configuration & Body & Left & Right & Left PA & Right PA \\
\midrule
RGB only & 25.07 & \underline{22.59} & 23.02 & 6.32 & 6.48 \\
Without global events & 24.05 & 22.80 & {21.17} & \underline{6.11} & \underline{6.16} \\
Without hand events & \underline{23.73} & 23.13 & 21.28 & 6.19 & 6.19 \\
Concatenation fusion & 25.17 & 23.25 & 22.45 & 6.12 & 6.23 \\
Without hand refinement & 25.52 & 22.62 & \underline{21.12} & 6.19 & 6.33 \\
\midrule
Full model & \textbf{22.66} & \textbf{20.33} & \textbf{20.39} & \textbf{5.91} & \textbf{6.11} \\
\bottomrule
\end{tabular*}
\par\medskip
\textbf{(b) EvUBody-Interact}\par\smallskip
\begin{tabular*}{\linewidth}{@{\extracolsep{\fill}}lrrrrr@{}}
\toprule
Configuration & Body & Left & Right & Left PA & Right PA \\
\midrule
RGB only & 49.30 & 35.01 & 43.20 & 8.09 & 8.17 \\
Without global events & 42.23 & 36.16 & 41.37 & \underline{7.65} & 8.11 \\
Without hand events & 45.13 & \underline{34.52} & 40.15 & \textbf{7.52} & \underline{7.88} \\
Concatenation fusion & 46.83 & \textbf{32.99} & \underline{39.68} & 7.79 & 8.00 \\
Without hand refinement & \textbf{39.75} & 36.29 & 40.00 & 7.90 & \textbf{7.85} \\
\midrule
Full model & \underline{42.19} & {35.79} & \textbf{39.06} & 7.68 & 8.15 \\
\bottomrule
\end{tabular*}%

\end{table}

\paragraph{Exposure and motion recovery.}
On EvUBody-OakInk2, the full model has the lowest observed MPJPE and PA-MPJPE at all seven RGB exposure settings from EV$-3$ to EV$+3$. Reductions relative to RGB only range from 8.41--10.71\% and 5.31--7.24\%, respectively (Appendix Table~\ref{tab:ablation_exposure}). Both metrics improve over RGB only at retained- and withheld-RGB timestamps (Appendix Table~\ref{tab:ablation_timestamps}). At withheld-RGB timestamps, interval displacement and bone-length errors are 24.91\% and 9.38\% lower than RGB only; the full model has the lowest observed error on both metrics (Appendix Table~\ref{tab:ablation_motion}). EvUBody-Interact exposure and temporal-subset results are reported in Appendix~\ref{app:interact_supplement}; lighting-stratified ablations in Appendix~\ref{app:interact_lighting} further separate the low-light and non-low-light groups.

\section{Conclusion}
We introduce EvUBody, a dataset and benchmark for joint reconstruction of upper-body motion and fine-grained two-hand articulation from sparse RGB observations and event streams. Its simulated and real subsets pair RGB--event observations with joint 3D motion annotations and sequence-level language descriptions, while markerless multiview capture preserves natural manipulation appearance. Our causal framework combines RGB-anchored hand regions, quality-conditioned cross-modal fusion, and joint-level spatiotemporal modeling to recover coordinated body--hand motion. Comparisons on both subsets show improved body and hand joint-position accuracy, while inter-frame evaluation and RGB exposure perturbation experiments further support the complementary value of events for reconstruction from sparse RGB observations.

We will publicly release the EvUBody datasets and our method implementation to provide reusable resources for event-assisted human manipulation data construction and coordinated motion reconstruction.

\paragraph{Ethics and data availability.}
All participants provided informed consent for data collection and public release in accordance with applicable ethical requirements. Identifying visual information is masked to protect privacy. Sample recordings are available on the \href{https://xplin13.github.io/EvUBody/}{project page}.

\section*{AI Use Statement}
We used generative AI tools to assist with general coding tasks, translation, manuscript editing, and scientific figure preparation. The research questions, methodological choices, experimental design, model training, and interpretation of results were developed and carried out by the authors without the involvement of generative AI. We subjected all AI-assisted outputs to two rounds of rigorous cross-checking to ensure the accuracy and integrity of the final manuscript, code, and figures.

\bibliography{introduction_refs,related_work_refs,dataset_refs,experiments_refs}

\begin{thebibliography}{40}
\providecommand{\natexlab}[1]{#1}
\providecommand{\url}[1]{\texttt{#1}}
\expandafter\ifx\csname urlstyle\endcsname\relax
  \providecommand{\doi}[1]{doi: #1}\else
  \providecommand{\doi}{doi: \begingroup \urlstyle{rm}\Url}\fi

\bibitem[Choutas et~al.(2020)Choutas, Pavlakos, Bolkart, Tzionas, and
  Black]{expose}
Vasileios Choutas, Georgios Pavlakos, Timo Bolkart, Dimitrios Tzionas, and
  Michael~J Black.
\newblock Monocular expressive body regression through body-driven attention.
\newblock In \emph{European Conference on Computer Vision}, pp.\  20--40.
  Springer, 2020.

\bibitem[Cuevas~Velasquez et~al.(2026)Cuevas~Velasquez, Yiannakidis, Shin,
  Becherini, H{\"o}schle, Tesch, Obersat, Alexiadis, Halilaj, and
  Black]{cuevas2026mamma}
Hanz Cuevas~Velasquez, Anastasios Yiannakidis, Soyong Shin, Giorgio Becherini,
  Markus H{\"o}schle, Joachim Tesch, Taylor Obersat, Tsvetelina Alexiadis, Eni
  Halilaj, and Michael~J. Black.
\newblock {MAMMA}: {Markerless Accurate Multi-person Motion Acquisition}.
\newblock In \emph{Proceedings of the IEEE/CVF Conference on Computer Vision
  and Pattern Recognition (CVPR)}, 2026.

\bibitem[Gallego et~al.(2020)Gallego, Delbr{\"u}ck, Orchard, Bartolozzi, Taba,
  Censi, Leutenegger, Davison, Conradt, Daniilidis,
  et~al.]{gallego2020eventbasedvisionsurvey}
Guillermo Gallego, Tobi Delbr{\"u}ck, Garrick Orchard, Chiara Bartolozzi, Brian
  Taba, Andrea Censi, Stefan Leutenegger, Andrew~J Davison, J{\"o}rg Conradt,
  Kostas Daniilidis, et~al.
\newblock Event-based vision: A survey.
\newblock \emph{IEEE transactions on pattern analysis and machine
  intelligence}, 44\penalty0 (1):\penalty0 154--180, 2020.

\bibitem[Gao et~al.(2025)Gao, Miao, and Han]{gao2025sambody4d}
Mingqi Gao, Yunqi Miao, and Jungong Han.
\newblock Sam-body4d: Training-free 4d human body mesh recovery from videos.
\newblock \emph{arXiv preprint arXiv:2512.08406}, 2025.
\newblock URL \url{https://arxiv.org/abs/2512.08406}.

\bibitem[Hoque et~al.(2026)Hoque, Huang, Yoon, sivapurapu, and
  Zhang]{hoque2026egodexlearningdexterousmanipulation}
Ryan Hoque, Peide Huang, David Yoon, Mouli sivapurapu, and Jian Zhang.
\newblock Egodex: Learning dexterous manipulation from large-scale egocentric
  video.
\newblock In \emph{International Conference on Learning Representations},
  volume 2026, pp.\  4218--4237, 2026.

\bibitem[Hu et~al.(2021)Hu, Liu, and Delbruck]{hu2021v2evideoframesrealistic}
Yuhuang Hu, Shih-Chii Liu, and Tobi Delbruck.
\newblock v2e: From video frames to realistic dvs events.
\newblock In \emph{2021 IEEE/CVF Conference on Computer Vision and Pattern
  Recognition Workshops (CVPRW)}, pp.\  1312--1321. IEEE, 2021.

\bibitem[Huang et~al.(2024)Huang, Taheri, Black, and
  Tzionas]{huang2024intercap}
Yinghao Huang, Omid Taheri, Michael~J Black, and Dimitrios Tzionas.
\newblock Intercap: Joint markerless 3d tracking of humans and objects in
  interaction from multi-view rgb-d images.
\newblock \emph{International Journal of Computer Vision}, 132\penalty0
  (7):\penalty0 2551--2566, 2024.

\bibitem[Huang et~al.(2022)Huang, Zhang, Heng, Shi, and Zhou]{huang2022real}
Zhewei Huang, Tianyuan Zhang, Wen Heng, Boxin Shi, and Shuchang Zhou.
\newblock Real-time intermediate flow estimation for video frame interpolation.
\newblock In \emph{European conference on computer vision}, pp.\  624--642.
  Springer, 2022.

\bibitem[Jiang et~al.(2024{\natexlab{a}})Jiang, Li, Zhang, Deng, and
  Shi]{evhandpose}
Jianping Jiang, Jiahe Li, Baowen Zhang, Xiaoming Deng, and Boxin Shi.
\newblock Evhandpose: Event-based 3d hand pose estimation with sparse
  supervision.
\newblock \emph{IEEE Transactions on Pattern Analysis and Machine
  Intelligence}, 46\penalty0 (9):\penalty0 6416--6430, 2024{\natexlab{a}}.

\bibitem[Jiang et~al.(2024{\natexlab{b}})Jiang, Zhou, Wang, Deng, Xu, and
  Shi]{jiang2024complementingeventstreamsrgb}
Jianping Jiang, Xinyu Zhou, Bingxuan Wang, Xiaoming Deng, Chao Xu, and Boxin
  Shi.
\newblock Complementing event streams and rgb frames for hand mesh
  reconstruction.
\newblock In \emph{2024 IEEE/CVF Conference on Computer Vision and Pattern
  Recognition (CVPR)}, pp.\  24944--24954. IEEE, 2024{\natexlab{b}}.

\bibitem[Kareer et~al.(2025{\natexlab{a}})Kareer, Patel, Punamiya, Mathur,
  Cheng, Wang, Hoffman, and Xu]{egomimic}
Simar Kareer, Dhruv Patel, Ryan Punamiya, Pranay Mathur, Shuo Cheng, Chen Wang,
  Judy Hoffman, and Danfei Xu.
\newblock Egomimic: Scaling imitation learning via egocentric video.
\newblock In \emph{2025 IEEE International Conference on Robotics and
  Automation (ICRA)}, pp.\  13226--13233. IEEE, 2025{\natexlab{a}}.

\bibitem[Kareer et~al.(2025{\natexlab{b}})Kareer, Pertsch, Darpinian, Hoffman,
  Xu, Levine, Finn, and Nair]{humantransfer}
Simar Kareer, Karl Pertsch, James Darpinian, Judy Hoffman, Danfei Xu, Sergey
  Levine, Chelsea Finn, and Suraj Nair.
\newblock Emergence of human to robot transfer in vision-language-action
  models.
\newblock \emph{arXiv preprint arXiv:2512.22414}, 2025{\natexlab{b}}.

\bibitem[Kim et~al.(2026)Kim, Wang, Fu, Chen, Lai, Finn, et~al.]{egopi}
Ji~Woong Kim, Ke~Wang, Zipeng Fu, Sirui Chen, Jeff Lai, Chelsea Finn, et~al.
\newblock Ego-pi: Vla fine-tuning for ego-centric human and robot data.
\newblock In \emph{Proceedings of the IEEE/CVF Conference on Computer Vision
  and Pattern Recognition}, pp.\  1515--1524, 2026.

\bibitem[Kim et~al.(2024)Kim, Jeong, Cho, Jeong, and
  Yoon]{kim2024realworldeventguidedlowlightvideo}
Taewoo Kim, Jaeseok Jeong, Hoonhee Cho, Yuhwan Jeong, and Kuk-Jin Yoon.
\newblock Towards real-world event-guided low-light video enhancement and
  deblurring.
\newblock In \emph{European Conference on Computer Vision}, pp.\  433--451.
  Springer, 2024.

\bibitem[Kocabas et~al.(2020)Kocabas, Athanasiou, and Black]{vibe}
Muhammed Kocabas, Nikos Athanasiou, and Michael~J Black.
\newblock Vibe: Video inference for human body pose and shape estimation.
\newblock In \emph{2020 IEEE/CVF Conference on Computer Vision and Pattern
  Recognition (CVPR)}, pp.\  5252--5262. IEEE, 2020.

\bibitem[Lang \& Chuah(2025)Lang and Chuah]{evt}
Bo~Lang and Mooi~Choo Chuah.
\newblock Event-guided video transformer for end-to-end 3d human pose
  estimation.
\newblock In \emph{2025 IEEE/CVF Winter Conference on Applications of Computer
  Vision (WACV)}, pp.\  5114--5124. IEEE, 2025.

\bibitem[Lepert et~al.(2025)Lepert, Fang, and
  Bohg]{lepert2026phantomtrainingrobotsrobots}
Marion Lepert, Jiaying Fang, and Jeannette Bohg.
\newblock Phantom: Training robots without robots using only human videos.
\newblock In \emph{Conference on Robot Learning (CoRL)}, Seoul, Korea, 2025.

\bibitem[Li et~al.(2025{\natexlab{a}})Li, Cao, Zhang, Rempe, Kautz, Iqbal, and
  Yuan]{genmo2025}
Jiefeng Li, Jinkun Cao, Haotian Zhang, Davis Rempe, Jan Kautz, Umar Iqbal, and
  Ye~Yuan.
\newblock Genmo: A generalist model for human motion.
\newblock In \emph{Proceedings of the IEEE/CVF International Conference on
  Computer Vision (ICCV)}, 2025{\natexlab{a}}.

\bibitem[Li et~al.(2025{\natexlab{b}})Li, Deng, Liang, Luo, Zhou, Yao, Zeng,
  Feng, Liang, Xu, et~al.]{vitra}
Qixiu Li, Yu~Deng, Yaobo Liang, Lin Luo, Lei Zhou, Chengtang Yao, Lingqi Zeng,
  Zhiyuan Feng, Huizhi Liang, Sicheng Xu, et~al.
\newblock Scalable vision-language-action model pretraining for robotic
  manipulation with real-life human activity videos.
\newblock \emph{arXiv preprint arXiv:2510.21571}, 2025{\natexlab{b}}.

\bibitem[Lin et~al.(2025)Lin, Lian, Yu, Yang, Shen, Wu, Miao, Jin, Shi, He,
  et~al.]{physbrain}
Xiaopeng Lin, Shijie Lian, Bin Yu, Ruoqi Yang, Zhaolong Shen, Changti Wu,
  Yuzhuo Miao, Yurun Jin, Yukun Shi, Jiyan He, et~al.
\newblock Physbrain: Human egocentric data as a bridge from vision language
  models to physical intelligence.
\newblock \emph{arXiv preprint arXiv:2512.16793}, 2025.

\bibitem[Lin et~al.(2026)Lin, Yang, Lian, Shen, Yu, Wu, Liu, Zhang, Li, Su,
  et~al.]{humanashumanoid}
Xiaopeng Lin, Ruoqi Yang, Shijie Lian, Zhaolong Shen, Bin Yu, Changti Wu,
  Haibao Liu, Yuxiang Zhang, Hong Li, Qiyuan Su, et~al.
\newblock Human-as-humanoid: Enabling zero-shot humanoid learning from ego-exo
  human videos with human-aligned embodiments.
\newblock \emph{arXiv preprint arXiv:2606.32009}, 2026.

\bibitem[Millerdurai et~al.(2024)Millerdurai, Luvizon, Rudnev, Jonas, Wang,
  Theobalt, and Golyanik]{ev2hands}
Christen Millerdurai, Diogo Luvizon, Viktor Rudnev, Andr{\'e} Jonas, Jiayi
  Wang, Christian Theobalt, and Vladislav Golyanik.
\newblock 3d pose estimation of two interacting hands from a monocular event
  camera.
\newblock In \emph{2024 International Conference on 3D Vision (3DV)}, pp.\
  291--301. IEEE, 2024.

\bibitem[Moon(2026)]{hand4wholepp}
Gyeongsik Moon.
\newblock Enhancing hands in 3d whole-body pose estimation with conditional
  hands modulator.
\newblock \emph{arXiv preprint arXiv:2603.14726}, 2026.

\bibitem[Pavlakos et~al.(2024)Pavlakos, Shan, Radosavovic, Kanazawa, Fouhey,
  and Malik]{hamer}
Georgios Pavlakos, Dandan Shan, Ilija Radosavovic, Angjoo Kanazawa, David
  Fouhey, and Jitendra Malik.
\newblock Reconstructing hands in 3d with transformers.
\newblock In \emph{2024 IEEE/CVF Conference on Computer Vision and Pattern
  Recognition (CVPR)}, pp.\  9826--9836. IEEE, 2024.

\bibitem[Rudnev et~al.(2021)Rudnev, Golyanik, Wang, Seidel, Mueller, Elgharib,
  and Theobalt]{eventhands}
Viktor Rudnev, Vladislav Golyanik, Jiayi Wang, Hans-Peter Seidel, Franziska
  Mueller, Mohamed Elgharib, and Christian Theobalt.
\newblock Eventhands: Real-time neural 3d hand pose estimation from an event
  stream.
\newblock In \emph{2021 IEEE/CVF International Conference on Computer Vision
  (ICCV)}, pp.\  12365--12375. IEEE, 2021.

\bibitem[Scarpellini et~al.(2021)Scarpellini, Morerio, and
  Del~Bue]{scarpellini2021lifting}
Gianluca Scarpellini, Pietro Morerio, and Alessio Del~Bue.
\newblock Lifting monocular events to 3d human poses.
\newblock In \emph{2021 IEEE/CVF Conference on Computer Vision and Pattern
  Recognition Workshops (CVPRW)}, pp.\  1358--1368. IEEE, 2021.

\bibitem[Shen et~al.(2024)Shen, Pi, Xia, Cen, Peng, Hu, Bao, Hu, and
  Zhou]{gvhmr}
Zehong Shen, Huaijin Pi, Yan Xia, Zhi Cen, Sida Peng, Zechen Hu, Hujun Bao,
  Ruizhen Hu, and Xiaowei Zhou.
\newblock World-grounded human motion recovery via gravity-view coordinates.
\newblock In \emph{SIGGRAPH Asia 2024 Conference Papers}, pp.\  1--11, 2024.

\bibitem[Shin et~al.(2024)Shin, Kim, Halilaj, and Black]{wham}
Soyong Shin, Juyong Kim, Eni Halilaj, and Michael~J Black.
\newblock Wham: Reconstructing world-grounded humans with accurate 3d motion.
\newblock In \emph{2024 IEEE/CVF Conference on Computer Vision and Pattern
  Recognition (CVPR)}, pp.\  2070--2080. IEEE, 2024.

\bibitem[Sun et~al.(2024)Sun, Wang, Zeng, Yin, Wei, Wang, Mei, Leung, Liu,
  Yang, et~al.]{sun2024aios}
Qingping Sun, Yanjun Wang, Ailing Zeng, Wanqi Yin, Chen Wei, Wenjia Wang, Haiyi
  Mei, Chi-Sing Leung, Ziwei Liu, Lei Yang, et~al.
\newblock Aios: All-in-one-stage expressive human pose and shape estimation.
\newblock In \emph{2024 IEEE/CVF Conference on Computer Vision and Pattern
  Recognition (CVPR)}, pp.\  1834--1843. IEEE, 2024.

\bibitem[Wang et~al.(2024{\natexlab{a}})Wang, Shi, Wang, Zhang, Fei-Fei, and
  Liu]{wang2024dexcap}
Chen Wang, Haochen Shi, Weizhuo Wang, Ruohan Zhang, Li~Fei-Fei, and C~Karen
  Liu.
\newblock Dexcap: Scalable and portable mocap data collection system for
  dexterous manipulation.
\newblock \emph{arXiv preprint arXiv:2403.07788}, 2024{\natexlab{a}}.

\bibitem[Wang et~al.(2024{\natexlab{b}})Wang, Lipson, and Deng]{wang2024sea}
Yihan Wang, Lahav Lipson, and Jia Deng.
\newblock Sea-raft: Simple, efficient, accurate raft for optical flow.
\newblock In \emph{European Conference on Computer Vision}, pp.\  36--54.
  Springer, 2024{\natexlab{b}}.

\bibitem[Wu et~al.(2026{\natexlab{a}})Wu, Liu, Lin, Zhu, Zhu, Li, and
  Li]{wu2026pear}
Jiahao Wu, Yunfei Liu, Lijian Lin, Ye~Zhu, Lei Zhu, Jingyi Li, and Yu~Li.
\newblock Pear: Pixel-aligned expressive human mesh recovery.
\newblock \emph{arXiv preprint arXiv:2601.22693}, 2026{\natexlab{a}}.

\bibitem[Wu et~al.(2026{\natexlab{b}})Wu, Fan, Liu, Luo, Lin, Yan, Wu, Lin, Ma,
  Wen, et~al.]{wu2026flashcapmillisecondaccuratehumanmotion}
Zekai Wu, Shuqi Fan, Mengyin Liu, Yuhua Luo, Xincheng Lin, Ming Yan, Junhao Wu,
  Xiuhong Lin, Yuexin Ma, Chenglu Wen, et~al.
\newblock Flashcap: Millisecond-accurate human motion capture via flashing leds
  and event-based vision.
\newblock \emph{arXiv preprint arXiv:2603.19770}, 2026{\natexlab{b}}.

\bibitem[Yan et~al.(2024)Yan, Zhang, Cai, Fan, Lin, Dai, Shen, Wen, Xu, Ma,
  et~al.]{reli11d}
Ming Yan, Yan Zhang, Shuqiang Cai, Shuqi Fan, Xincheng Lin, Yudi Dai, Siqi
  Shen, Chenglu Wen, Lan Xu, Yuexin Ma, et~al.
\newblock Reli11d: A comprehensive multimodal human motion dataset and method.
\newblock In \emph{2024 IEEE/CVF Conference on Computer Vision and Pattern
  Recognition (CVPR)}, pp.\  2250--2262. IEEE, 2024.

\bibitem[Yang et~al.(2025)Yang, Yu, Wu, Yan, Li, Cheng, Zou, Fang, Cheng, Qiu,
  et~al.]{yang2025egovlalearningvisionlanguageactionmodels}
Ruihan Yang, Qinxi Yu, Yecheng Wu, Rui Yan, Borui Li, An-Chieh Cheng, Xueyan
  Zou, Yunhao Fang, Xuxin Cheng, Ri-Zhao Qiu, et~al.
\newblock Egovla: Learning vision-language-action models from egocentric human
  videos.
\newblock \emph{arXiv preprint arXiv:2507.12440}, 2025.

\bibitem[Yin et~al.(2025)Yin, Cai, Wang, Zeng, Wei, Sun, Mei, Wang, Pang,
  Zhang, et~al.]{yin2025smplest}
Wanqi Yin, Zhongang Cai, Ruisi Wang, Ailing Zeng, Chen Wei, Qingping Sun, Haiyi
  Mei, Yanjun Wang, Hui~En Pang, Mingyuan Zhang, et~al.
\newblock Smplest-x: Ultimate scaling for expressive human pose and shape
  estimation.
\newblock \emph{IEEE Transactions on Pattern Analysis and Machine
  Intelligence}, 2025.

\bibitem[Zhai et~al.(2026)Zhai, Shi, Guo, Yang, and
  Wang]{zhai2026evlaeventaugmentedvisionlanguageactionmodel}
Jiajun Zhai, Hao Shi, Shangwei Guo, Kailun Yang, and Kaiwei Wang.
\newblock E-vla: Event-augmented vision-language-action model for dark and
  blurred scenes.
\newblock \emph{arXiv preprint arXiv:2604.04834}, 2026.

\bibitem[Zhan et~al.(2024)Zhan, Yang, Zhao, Mao, Xu, Lin, Li, and
  Lu]{zhan2024oakink2datasetbimanualhandsobject}
Xinyu Zhan, Lixin Yang, Yifei Zhao, Kangrui Mao, Hanlin Xu, Zenan Lin, Kailin
  Li, and Cewu Lu.
\newblock Oakink2: A dataset of bimanual hands-object manipulation in complex
  task completion.
\newblock In \emph{2024 IEEE/CVF Conference on Computer Vision and Pattern
  Recognition (CVPR)}, pp.\  445--456. IEEE, 2024.

\bibitem[Zhang et~al.(2023)Zhang, Tian, Zhang, Li, An, Sun, and Liu]{pymafx}
Hongwen Zhang, Yating Tian, Yuxiang Zhang, Mengcheng Li, Liang An, Zhenan Sun,
  and Yebin Liu.
\newblock Pymaf-x: Towards well-aligned full-body model regression from
  monocular images.
\newblock \emph{IEEE Transactions on Pattern Analysis and Machine
  Intelligence}, 45\penalty0 (10):\penalty0 12287--12303, 2023.

\bibitem[Zou et~al.(2021)Zou, Guo, Zuo, Wang, Wang, Hu, Chen, Gong, and
  Cheng]{eventhpe}
Shihao Zou, Chuan Guo, Xinxin Zuo, Sen Wang, Pengyu Wang, Xiaoqin Hu, Shoushun
  Chen, Minglun Gong, and Li~Cheng.
\newblock Eventhpe: Event-based 3d human pose and shape estimation.
\newblock In \emph{2021 IEEE/CVF International Conference on Computer Vision
  (ICCV)}, pp.\  10976--10985. IEEE, 2021.

\end{thebibliography}
\bibliographystyle{iclr2027_conference}
\clearpage
\appendix
\setcounter{table}{0}
\renewcommand{\thetable}{A\arabic{table}}
\renewcommand{\theHtable}{A\arabic{table}}
\section{Capture, Reference Annotation, and Data Splits}
\label{app:data}
\paragraph{Inventory and task scope.}

\begin{figure}[t]
\centering
\begin{minipage}[b]{0.49\linewidth}
\centering
\includegraphics[width=\linewidth]{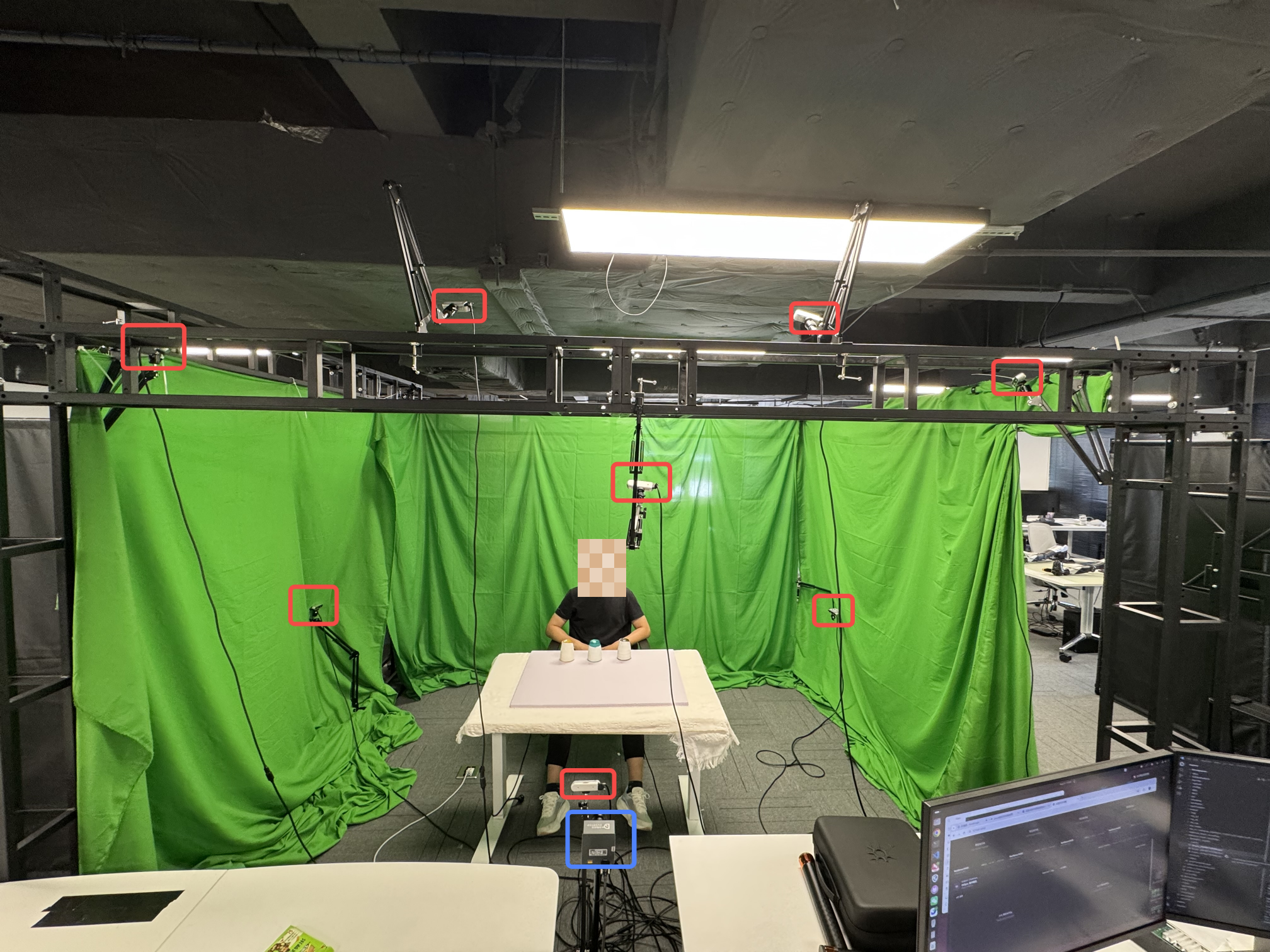}
\par\vspace{2pt}{\small (a) Camera arrangement\par}
\end{minipage}\hfill
\begin{minipage}[b]{0.49\linewidth}
\centering
\includegraphics[width=\linewidth]{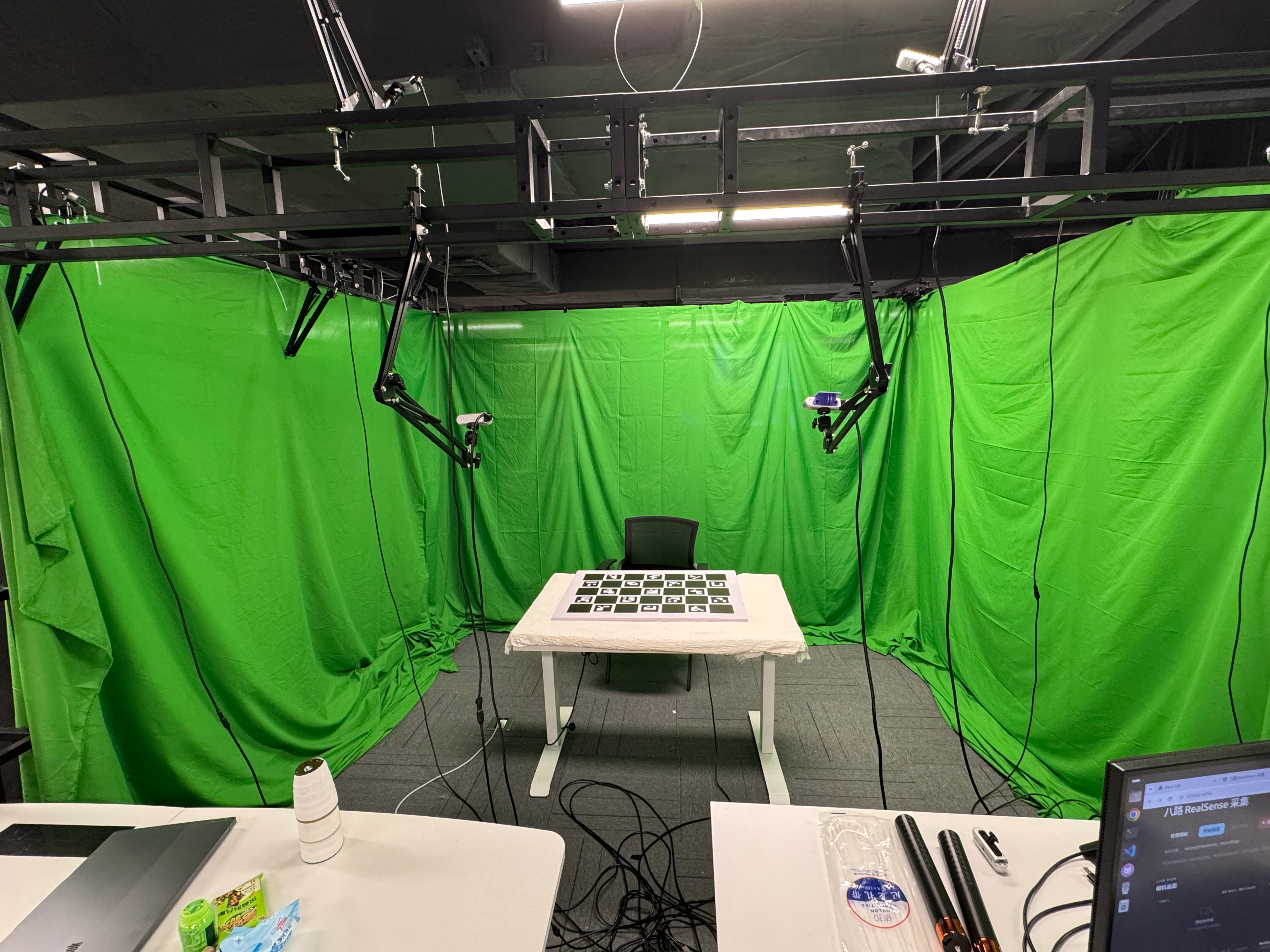}
\par\vspace{2pt}{\small (b) Calibration scene\par}
\end{minipage}
\caption{Capture and annotation systems. (a) Eight RealSense D435i cameras (red) provide multi-view RGB for offline MAMMA reference annotation; DVSync (blue) records APS RGB and events for reconstruction. The streams use software time alignment, not shared hardware exposure triggering. (b) Calibration scene.}
\label{fig:capture_setup}
\end{figure}

The real capture inventory contains 1,809 video groups totaling 21,151.93 seconds, with mean/median duration 11.69/10.00 seconds and range 4.20--51.73 seconds. 
The 12 task categories are pick-and-place, precision grasping, opening/disassembly, rotation/tool use, pouring/transfer, continuous control, surface cleaning, deformable-object manipulation, bimanual assembly, handover/regrasping, constrained-space manipulation, and failure recovery. Operating hand, speed, target position, and occlusion vary within task specifications. 

\begin{table}[htbp]\centering\small
\caption{Real-data video inventory by participant-disjoint split. Task categories are shared across splits. Counts precede independent reference-pose quality validation.}
\label{tab:interact_split}
\begin{tabular*}{\linewidth}{@{\extracolsep{\fill}}lrrr@{}}\toprule
Split & Participants & Video groups & Duration\\\midrule
Train &10&1,199&3:54:20\\Validation &2&238&0:49:21\\Test &3&372&1:08:51\\\bottomrule
\end{tabular*}\end{table}

\paragraph{Sensors, spatial calibration, and production synchronization.}
The production capture system uses eight Intel RealSense D435i cameras to record RGB video. As shown in Figure~\ref{fig:capture_setup}, the capture metadata record eight $1920\times1080$ RGB streams at 30\,fps, DVSync APS images at $3840\times2160$, and DVS events at $1280\times720$, with on/off bias values of 40/40. APS acquisition rate is not inferred from the multi-view RGB rate, and no depth input is used in the annotation pipeline. A shared calibration board establishes a common world coordinate system: the board is observed simultaneously by multiple cameras, and calibration observations collectively cover all cameras to establish cross-view spatial relationships.

The production RGB streams use host-time-based software synchronization on a nominal 30\,Hz timeline, without shared hardware exposure triggering. In our test, the maximum timestamp discrepancy among the eight raw RGB streams was 19\,ms. We subsequently established cross-view frame correspondences through offline frame-by-frame comparison and temporal correction to reduce the effect of temporal misalignment on skeleton reconstruction.

The event camera also uses host-time-based software synchronization. We observed an initial delay of approximately 30\,ms between its APS images and the multi-view RGB video. During data processing, frame-by-frame comparison of APS and RGB images was used to estimate and correct this offset, thereby establishing temporal correspondence between the event data and the reference skeleton labels. The 19\,ms RGB timestamp discrepancy and the approximately 30\,ms cross-modal delay are pre-correction measurements; neither represents the residual synchronization error after correction.

\paragraph{Reference fitting.}
The deployed MAMMA pipeline uses SAM2 masks and MammaNet dense predictions (512 points, visibility, and contact probabilities), followed by cross-view association, triangulation, and SMPL-X optimization. Cameras 01--08 provide fitting observations; APS is output-only and DVS is excluded. The executed optimizer is LBFGS in four stages, despite an Adam field in the saved configuration. Table~\ref{tab:mamma_stages} records the main settings. Body shape is shared over a sequence; temporal regularization and possible backward mask propagation use future information. The references are consequently offline, noncausal annotations.

\begin{table}[htbp]\centering\small
\caption{Recorded MAMMA fitting stages. Iterations are outer-loop limits; weights describe the deployed configuration.}
\label{tab:mamma_stages}
\begin{tabular*}{\linewidth}{@{\extracolsep{\fill}}lrp{9.2cm}@{}}\toprule
Stage & Limit & Parameters and main constraints\\\midrule
1&50&Global rotation/translation; reprojection 20, triangulated 3D 100.\\
2&500&Pose including hands (excluding jaw), shape, translation; reprojection 100, shape prior 1.\\
3&100&Pose, shape, translation; reprojection 120, angular acceleration 0.003, 3D temporal term 0.03.\\
4&25&Body-parameter gradient mask; reprojection 300, angular acceleration 0.005, 3D temporal term 0.05, configured intersection weight 1.\\\bottomrule
\end{tabular*}\end{table}

The angular-acceleration implementation retains its default $dt=1/20$; the caller does not override it for 30\,Hz input. The translation temporal term compares a square-root displacement quantity with $0.02^2$, and is not interpreted as a 2\,cm hard filter. These settings describe the annotations used, not corrected labels. APS overlays separately map frame times, interpolate adjacent reference joints, and project them.

\paragraph{Annotation choice and offline cost.}
We selected the multi-view RGB-based MAMMA method to obtain complete body and detailed hand labels while preserving the appearance of natural manipulation. In the marker placement configurations and reconstruction procedures we tested, continuously obtaining stable body skeletons and fine-grained hand labels together was difficult, limiting their suitability for joint upper-body and two-hand annotation. In tests combining motion-capture gloves with a body motion-capture system, we also observed pose biases at the wrist connection, including inward bending. Gloves additionally occlude bare-hand appearance, introducing a visual domain difference from everyday bare-hand activities. The production dataset therefore uses multi-view visual reference annotation without motion-capture suits or gloves. This annotation is performed offline and takes approximately 1.33\,s per frame on a single NVIDIA RTX PRO 6000 GPU.

\paragraph{Published MAMMA accuracy and metric interpretation.}
MAMMA generates the dataset's 3D reference skeletons, whose reliability we assess using a separate optical motion-capture experiment. In the original paper's held-out-marker evaluation, MAMMA and Vicon-based MoSh++ reconstruction have mean 3D position errors of 22.481\,mm and 21.619\,mm, respectively, a difference of 0.862\,mm~\citep[Section~5.5]{cuevas2026mamma}. This comparison indicates similar mean errors under that evaluation protocol. The 0.862\,mm value is a difference between errors; it is neither MAMMA's absolute reconstruction error nor evidence of sub-millimeter accuracy. We report our joint-position evaluation separately from those published held-out-marker errors.

\paragraph{Independent optical motion-capture validation.}
We conducted optical motion-capture validation in a larger capture space with three participants wearing motion-capture suits with attached reflective markers. For each participant, we selected one sequence from each of 30 base action categories, yielding 90 validation sequences. Body markers followed the manufacturer's 50-marker layout, with additional hand markers on the fingers, fingertips, hand dorsum, and wrist region. We fitted a parametric body model to the captured 3D marker trajectories using MoSh++ to obtain reference poses. We then compared the corresponding 57 upper-body and hand skeletal joints from the MAMMA reconstructions and the fitted reference poses frame by frame.

The validation system uses eight LUSTER SWIFT120A cameras configured at $4096\times3072$ resolution and 120\,fps. The cameras connect to Motar software over Ethernet for 3D marker reconstruction and pose estimation. The reconstructed results are transmitted to the acquisition program at 60\,Hz using ZeroMQ/TCP, with Protocol Buffers encoding. The camera acquisition rate and the transmitted output rate are therefore distinct.

\paragraph{Validation timing and sample matching.}
Temporal alignment uses the 30\,Hz acquisition timeline established by the Hikvision camera group through IEEE~1588 PTP and scheduled triggering. A mapping between device clocks and the host's high-resolution monotonic clock (QPC) converts the host reception times of optical motion-capture frames to the common timeline. The base matching tolerance is half the median observed reception interval, approximately 8.33\,ms at a 60\,Hz output rate; samples that fail the matching criterion are excluded. This tolerance concerns reception-time matching. Optical motion-capture acquisition, processing, and transmission delays have not been independently calibrated, so the tolerance cannot be interpreted as cross-device physical synchronization accuracy. This validation setup is distinct from the RealSense-based, software-aligned production system described above. For any timestamp affected by a dropped camera frame, we exclude all data associated with that timestamp from evaluation. Approximately 90\% of frames remain usable after filtering, and only retained valid timestamps contribute to the reported error.

\paragraph{Validation error and scope.}
After a fixed coordinate transformation and root alignment, the mean Euclidean joint-position error between the MAMMA-based skeletons and the MoSh++-fitted marker-based reference, aggregated over all retained valid timestamps and all 57 corresponding joints, was 3.4\,mm (overall root-aligned MPJPE). This result measures relative joint-position agreement under the stated validation and sample-matching protocol; it does not measure global translation accuracy. It is a joint-position statistic from our experiment and is not directly comparable to the held-out-marker errors reported in the original MAMMA evaluation.

\section{Event Simulation and Input Representation}
\label{app:event}
\paragraph{Simulation.}
OakInk2 source RGB is nominally 30 fps at $848\times480$; events use a $640\times480$ grid. Recorded v2e settings are seed 1, SuperSloMo enabled with \texttt{SuperSloMo39.ckpt}, batch size 16, automatic timestamp resolution disabled, and requested resolution 0.01 seconds. The noisy preset specifies positive/negative thresholds 0.2/0.2, threshold standard deviation 0.05, cutoff 30\,Hz, leak 0.1\,Hz, shot noise 5\,Hz, and zero refractory period. Saved examples use fourfold interpolation (8.33\,ms intervals). Integer microsecond storage does not imply microsecond physical observations or supervision. The exact v2e revision remains to be recorded.

Under the ideal event model~\citep{gallego2020eventbasedvisionsurvey},
\begin{equation}
L(\mathbf x_i,u_i)-L(\mathbf x_i,u_i^-)=p_i C,\qquad L=\log I,
\end{equation}
where $u_i^-$ is the preceding event time at that pixel and $C$ is a contrast threshold. The simulator approximates intensity changes from interpolated source video. Events are generated before RGB restriction, and interpolation may depend on subsequent source images.

\paragraph{Clock mapping and windows.}
For the recorded generation recipe, raw event seconds are mapped to source-frame coordinates by $u=30t_{\mathrm{raw}}(M-1)/M+0.125$, with $M=4(N-1)$ and $N$ source images. This calibration is recipe-specific. The short window is $[\max(t-1,0),t)$; the long window starts at the latest retained RGB index when RGB is withheld, and at the preceding retained index when RGB is present. Both are empty at $t=0$ and exclude events exactly at $t$.

\paragraph{Channels.}
For a window beginning at $\ell$, normalized event time is $a=\operatorname{clip}((u-\ell)/\max(t-\ell,1),0,1-10^{-7})$. The time bin is $\lfloor2a\rfloor$. Channels are ordered ON-early, ON-late, OFF-early, OFF-late, ON-last-time, OFF-last-time; short-window channels precede long-window channels. Counts use $\log(1+n)/\log256$ without count clipping. Last-time surfaces store the maximum $a$ per pixel and polarity, with zero for empty locations. They are not exponentially decaying surfaces. Maps are constructed on the native event grid before resizing or hand sampling.

\section{Network and Training Details}
\label{app:implementation}
\paragraph{RGB and event encoders.}
RGB inputs are cached at $384\times384$. The coarse path average-pools to $128\times128$ and uses three convolutional blocks with 32/64/128 channels, GroupNorm, and SiLU. A pose head predicts body nodes and hand regions, followed by shared coarse hand decoding.

Spatial refinement uses a ViT-H/16 encoder with 32 Transformer blocks, 16 attention heads, a feature dimension of 1280, and 80 task tokens. Cached RGB images are resized to $256\times192$ using nearest-neighbor interpolation, with values in $[0,1]$ and no ImageNet mean/std normalization. The encoder produces a final $1280\times16\times12$ patch feature map. Task tokens participate in encoder attention, but their output embeddings are not passed to the pose decoder; the 57 joint tokens are constructed separately downstream.

Three trainable $1\times1$ projections map this final patch feature map to 128, 256, and 512 channels. The resulting maps are bilinearly resampled to $48\times48$, $24\times24$, and $12\times12$, respectively, with \texttt{align\_corners=False}. Lateral projections map each scale to 64 channels before resampling to $48\times48$, summation, and refinement. Heatmaps, projection priors, and joint embeddings support 2.5D corrections and metric recovery with camera intrinsics. A final $1\times1$ projection produces 128-channel appearance features for RGB--event fusion. All parameters are jointly optimized. 

Global event maps are resized to $128\times128$. Primary and context hand maps use bilinear sampling at $192\times192$ and $96\times96$, with zero padding and \texttt{align\_corners=False}. Fusion has 128 channels. Spatial and temporal Transformers each use one layer, four heads, and 256-dimensional feed-forward blocks. Temporal attention sees the current and preceding 32 original timestamps. The hand-refinement Transformer has two layers shared by the hands.

\paragraph{Region geometry and auxiliary branch.}
Let $\mathbf l,\mathbf h$ be coordinatewise extrema of the 21 projected hand nodes from the latest retained RGB prediction. In normalized image coordinates,
\begin{equation}
\mathbf c=(\mathbf l+\mathbf h)/2,\qquad s=\operatorname{clip}(1.5\max(\mathbf h-\mathbf l),0.10,0.90).
\end{equation}
The primary square is $[\mathbf c-s/2,\mathbf c+s/2]$; the context square is concentric with side $1.75s$. Crops stay fixed between RGB updates. Auxiliary logits are predicted from $32\times32$ RGB features and combined with a spatial prior of $\sigma=0.25$. A separate RGB-conditioned predictor uses observation age and period to estimate region parameters and confidence. Auxiliary centers and scales do not control actual sampling. Confidence is supervised against the primary-box IoU, and its mean over hands enters fusion. Historical pose differences are divided by $\max(\mathrm{period},1)$ and clipped coordinatewise to $\pm0.1$ before temporal-token construction.

\paragraph{Initialization and context.}
The first RGB frame is always retained. Previous and current anchors initially coincide, with zero motion difference and empty event windows. Each clip contains 448 owned supervision timestamps, 32 history positions, and three anchor-context positions. Validity masks suppress padded context in attention and scoring; context is not supervised twice. An empty event window does not invalidate an otherwise valid target. The protocol does not test RGB-free cold starts.

\paragraph{Losses.}
The implemented weights are
\begin{equation}
\begin{split}
\mathcal L={}&\mathcal L_{\mathrm{abs}}+\mathcal L_{\mathrm{hand}}
+0.2\mathcal L_{\mathrm{coarse}}+0.5\mathcal L_{\mathrm{rgb}}\\
&+0.5\mathcal L_{\mathrm{interval}}+0.2\mathcal L_{\mathrm{increment}}
+0.05\mathcal L_{\mathrm{bone}}+0.1\mathcal L_{\mathrm{roi}}.
\end{split}
\end{equation}
Coordinates are in meters. Absolute pose distances are normalized by 0.05; wrist-relative fine/coarse hand distances by 0.02; interval, adjacent displacement, and hand bone-length errors by 0.01. The RGB term sums its normalized absolute and wrist-relative errors. Region supervision combines center L1, box L1, $0.1$ times confidence BCE, and $0.1$ times target-to-predicted heatmap KL. The IoU confidence target is detached. Ground-truth heatmap standard deviations are clipped to $[0.04,0.4]$.

Each term first averages over its valid nodes, edges, or hands at a timestamp, then normalizes by owned target count. Invalid terms contribute zero. Hand terms require a valid wrist. Interval terms require a withheld target and a valid in-clip anchor; adjacent terms require consecutive original indices and valid endpoints. These are displacement losses, without division by seconds. RGB supervision is normalized by owned targets rather than retained-image count. This training reduction differs from the valid-node-weighted evaluation.

\paragraph{Optimization and exposure.}
The EvUBody-OakInk2 configuration uses single-stage joint optimization on eight RTX PRO 6000 Blackwell GPUs with BF16 mixed precision. Each global batch contains eight clips, each with 448 supervised timestamps and 35 context positions (32 history and three anchor-context positions). Ablation runs use 40 training epochs and the final checkpoint.

AdamW starts at $10^{-5}$ for the ViT-H/16 encoder and $10^{-4}$ for all remaining parameters, including the feature adapters, with weight decay $10^{-4}$ and gradient norm clipping at 1.0. There are 280 updates per epoch and a global batch of eight clips. Warm-up lasts 560 updates; cosine decay reaches 0.1 of the base rates at epoch 40, which are held through epoch 60. The final checkpoint is used. Our model has 635,345,709 trainable parameters (approximately 635.35M), including 631,014,400 in the ViT-H/16 encoder.

For nonzero exposure $e$, with $X=T_{\mathrm{sRGB}\to\mathrm{linear}}(I)$,
\begin{equation}
I'=T_{\mathrm{linear}\to\mathrm{sRGB}}\!\left(\operatorname{clip}\left[2^eX+\sqrt{10^{-4}2^eX}\,\epsilon_s+0.003\epsilon_r,0,1\right]\right),
\end{equation}
where $\epsilon_s,\epsilon_r$ are independent standard Gaussians; $e=0$ returns the original image. Training equally weights original, underexposed ($e\sim U[-3,-1]$), and overexposed ($e\sim U[1,3]$) losses. Final evaluation uses $e\in\{-3,-2,-1,0,1,2,3\}$ with deterministic sequence/frame/condition noise based on seed 314159. Events and references remain fixed. This is a signal-dependent Gaussian approximation, not Poisson sampling or a joint physical sensor simulation.

\section{Skeleton and Metric Definitions}
\label{app:metrics}
\paragraph{Node mapping.}
The 57-node order is 15 body nodes, 21 left-hand nodes, and 21 right-hand nodes. Body SMPL-X source indices are
\begin{quote}\small\ttfamily
0, 3, 9, 12, 15, 16, 18, 20, 17, 19, 21, 20, 21, 13, 14.
\end{quote}
Body positions 11/12 are replaced by the mean of the corresponding hand's non-thumb MCP nodes (local indices 5,9,13,17). The left-hand source indices are
\begin{quote}\small\ttfamily
20, 37, 38, 39, 66, 25, 26, 27, 67, 28, 29, 30, 68, 34, 35, 36, 69, 31, 32, 33, 70,
\end{quote}
and the right-hand indices are
\begin{quote}\small\ttfamily
21, 52, 53, 54, 71, 40, 41, 42, 72, 43, 44, 45, 73, 49, 50, 51, 74, 46, 47, 48, 75.
\end{quote}
Each hand contains the wrist followed by thumb, index, middle, ring, and little finger chains. Tips come from extended model joints. Body wrists at indices 7/10 duplicate hand wrists at global indices 15/36. Duplicates and derived centers retain their weights in overall scoring. The hand-bone parent list for children 1--20 is
\begin{quote}\small\ttfamily
0,1,2,3, 0,5,6,7, 0,9,10,11, 0,13,14,15, 0,17,18,19.
\end{quote}

\paragraph{Coordinate and alignment rules.}
OakInk2 uses the allocentric top RGB camera (serial 104422071041), metric coordinates, and conversion to millimeters for reporting. Valid reference nodes are finite and in front of the camera; this is not an occlusion-visibility label. MPJPE is $1000\sum_{t,j}m_{t,j}\|\widehat Y_{t,j}-Y_{t,j}\|_2/\sum_{t,j}m_{t,j}$. Overall PA applies one per-frame similarity transform with determinant-positive rotation to valid 57-node sets; independent hand PA fits each 21-node hand separately. Wrist-relative error subtracts each prediction's and reference's own wrist without rotation or scale fitting. Frames with fewer than three usable points or insufficient rank are excluded from PA. Region results use body indices 0--14, left 15--35, right 36--56, and body wrists 7/10.

\paragraph{Motion and structure.}
For a withheld timestamp $t$ and latest retained anchor $a(t)$, interval error averages
\begin{equation}
1000\left\|(\widehat Y_{t,j}-\widehat Y_{a(t),j})-(Y_{t,j}-Y_{a(t),j})\right\|_2
\end{equation}
over valid endpoint pairs with an in-clip anchor. Bone-length error averages the absolute difference between predicted and reference edge lengths over the 40 hand edges. Both are in mm, not mm/s. All metrics sum errors and valid counts across sequences before division. Padding and non-owned targets are excluded; no unweighted mean of sequence means is used.

\section{Supplementary Ablation Results}
\label{app:ablation}
\subsection{Evaluation Protocol and Configuration Scope}
\label{app:ablation_protocol}
\paragraph{Data and checkpoints.}
We use the EvUBody-OakInk2 validation split (71 sequences; 126,571 timestamps). With $k=3$ and phase zero, 42,216 timestamps retain RGB and 84,355 withhold it. All runs use seed 42 and the final epoch-40 checkpoint; the original learning-rate schedule spans 40 epochs. Unless stated otherwise, evaluation uses withheld-RGB timestamps at EV0. These single-seed validation results do not include multi-seed uncertainty estimates, an independent test split, or EvUBody-Interact measurements.

\paragraph{Configurations.}
\leavevmode{}The full model and all ablation configurations use the same RGB-anchored hand-region policy described in Section~\ref{sec:method}: hand regions are derived from the latest available RGB-predicted joints and held fixed until the next RGB update. Auxiliary localization predictions do not determine the actual crop centers or scales. The full model retains auxiliary localization, confidence supervision, and associated fusion inputs. Concatenation fusion retains both modalities, convolution, and an RGB residual. Removing hand refinement preserves the prediction head and wrist consistency.

\paragraph{Alignment and aggregation.}
Overall errors cover 57 nodes (15 body and 21 per hand), including duplicated wrists and derived hand centers. Overall PA-MPJPE uses one reflection-free similarity alignment per frame; hand PA-MPJPE aligns each hand independently. Valid-joint weighting means all-timestamp errors need not equal the unweighted mean of retained and withheld errors. This overall scope differs from the hand-only baseline metrics in Table~\ref{tab:baseline_scope}. Errors are in mm; lower is better. Bold marks column minima.

\vspace{-10pt}
\begin{table}[!htbp]
\centering\small
\setlength{\tabcolsep}{2pt}
\caption{Exposure perturbations at withheld-RGB timestamps. Panels report (a) MPJPE and (b) overall PA-MPJPE over the 57-node representation. Events and annotations remain fixed.}
\label{tab:ablation_exposure}

\textbf{(a) MPJPE}\par\smallskip
\begin{tabular*}{\linewidth}{@{\extracolsep{\fill}}lrrrrrrr@{}}
\toprule
Configuration & EV$-3$ & EV$-2$ & EV$-1$ & EV0 & EV$+1$ & EV$+2$ & EV$+3$ \\
\midrule
RGB only & 24.75 & 24.36  & 23.95 & 23.40 & 23.44  & 24.28  & 27.70\\
Without global events & 23.84  & 22.90  & 22.59 & 22.16  & 22.89 & 22.92  & 26.67  \\
Without hand events & 23.99  & 23.03 & 22.87  & 22.24 & 22.58  & 23.09  & 26.72  \\
Concatenation fusion & 24.88  & 23.98  & 23.58  & 23.09  & 23.45 & 23.67& 26.89  \\
Without hand refinement& 24.35 & 23.38 & 23.03  & 22.46 & 22.73  & 23.13  & 27.12  \\
\midrule
Full model & \textbf{22.43} & \textbf{21.75} & \textbf{21.43} & \textbf{20.97} & \textbf{21.19} & \textbf{21.74} & \textbf{25.37} \\
\bottomrule
\end{tabular*}\par\medskip

\textbf{(b) PA-MPJPE}\par\smallskip
\begin{tabular*}{\linewidth}{@{\extracolsep{\fill}}lrrrrrrr@{}}
\toprule
Configuration & EV$-3$ & EV$-2$ & EV$-1$ & EV0 & EV$+1$ & EV$+2$ & EV$+3$ \\
\midrule
RGB only& 15.32& 15.05 & 14.78 & 14.53  & 14.55  & 14.82 & 16.77  \\
Without global events  & 14.73  & 14.06 & 13.83  & 13.59  & 13.65  & 14.04& 15.91 \\
Without hand events & 14.67 & 14.10 & 14.00  & 13.73 & 13.85  & 14.15 & 15.99  \\
Concatenation fusion & 14.99  & 14.28 & 14.18  & 13.94 & 14.00 & 14.29  & 16.31  \\
Without hand refinement & 14.83  & 14.18  & 14.03  & 13.76 & 13.85 & 14.04 & 16.12  \\
\midrule
Full model & \textbf{14.44} & \textbf{13.96} & \textbf{13.74} & \textbf{13.57} & \textbf{13.62} & \textbf{13.89} & \textbf{15.88} \\
\bottomrule
\end{tabular*}\par\medskip
\end{table}

\subsection{Robustness to RGB Exposure Perturbations}
Table~\ref{tab:ablation_exposure} evaluates seven exposure settings using the same checkpoint for each configuration. Perturbations modify only RGB inputs; events and annotations remain unchanged. They measure sensitivity to RGB exposure degradation, rather than jointly simulating both sensors' responses to physical lighting changes. The full model has the lowest observed MPJPE and PA-MPJPE at every setting, with reductions of 8.41--10.71\% and 5.31--7.24\%, respectively, relative to RGB only. At EV$-3$ and EV$+3$, its MPJPE is 22.43\,mm and 25.37\,mm, compared with 24.75\,mm and 27.70\,mm for RGB only.

\subsection{Retained- and Withheld-RGB Timestamps}
Table~\ref{tab:ablation_timestamps} reports all timestamps and the two observation subsets. The full model achieves MPJPE of 20.81\,mm overall, 20.50\,mm at retained-RGB timestamps, and 20.97\,mm at withheld-RGB timestamps, with corresponding PA-MPJPE of 13.50\,mm, 13.36\,mm, and 13.57\,mm. It has the lowest MPJPE in all three subsets and the lowest PA-MPJPE over all and withheld-RGB timestamps. At retained-RGB timestamps, its PA-MPJPE ties with the variant without global events at the reported precision (13.36\,mm). Both metrics remain lower than RGB only in all three subsets, showing that the observed gains extend to timestamps with and without current RGB input.

\vspace{-10pt}

\begin{table}[!htbp]
\centering
\small
\setlength{\tabcolsep}{3pt}
\caption{Errors under EV0 over all, retained-RGB (Ret.), and withheld-RGB (With.) timestamps. M denotes MPJPE and PA denotes overall PA-MPJPE. Each subset is aggregated by valid-joint counts.}
\label{tab:ablation_timestamps}
\begin{tabular*}{\linewidth}{@{\extracolsep{\fill}}lrrrrrr@{}}
\toprule
Configuration & All M & All PA & Ret. M & Ret. PA & With. M & With. PA \\
\midrule
RGB only  & 23.09  & 14.41& 22.48 & 14.16  & 23.40  & 14.53  \\
Without global events  & 22.00 & 13.51 & 21.67  & 13.36 & 22.16 & 13.59 \\
Without hand events & 22.09  & 13.66  & 21.79  & 13.51 & 22.24 & 13.73 \\
Concatenation fusion& 22.94  & 13.86 & 22.66  & 13.72  & 23.09 & 13.94 \\
Without hand refinement & 22.30  & 13.69  & 21.99 & 13.55  & 22.46 & 13.76  \\
\midrule
Full model & \textbf{20.81} & \textbf{13.50} & \textbf{20.50} & \textbf{13.36} & \textbf{20.97} & \textbf{13.57} \\
\bottomrule
\end{tabular*}
\end{table}

\subsection{Motion Recovery and Skeletal Structure}
Table~\ref{tab:ablation_motion} complements position errors with interval displacement and bone-length errors at withheld-RGB timestamps under EV0. Interval displacement measures motion relative to the latest retained RGB observation; it is a displacement error in mm, not a velocity or jitter metric. Relative to RGB only, the full model reduces displacement error from 2.93\,mm to 2.20\,mm (24.91\%) and bone-length error from 1.92\,mm to 1.74\,mm (9.38\%). It has the lowest observed error on both metrics among these checkpoints.

\vspace{-10pt}

\begin{table}[!htbp]
\centering
\small
\setlength{\tabcolsep}{3pt}
\caption{Interval displacement and bone-length errors at withheld-RGB timestamps under EV0. Displacement is referenced to the latest retained RGB observation; bone-length error uses 20 edges per hand. Both metrics are in mm.}
\label{tab:ablation_motion}
\begin{tabular*}{\linewidth}{@{\extracolsep{\fill}}lrr@{}}
\toprule
Configuration & Interval displacement & Bone-length error \\
\midrule
RGB only & 2.93 & 1.92\\
Without global events& 2.22  & 1.79 \\
Without hand events & 2.22 & 1.81 \\
Concatenation fusion  & 2.21 & 1.78 \\
Without hand refinement & 2.35 & 1.76 \\
\midrule
Full model & \textbf{2.20} & \textbf{1.74} \\
\bottomrule
\end{tabular*}
\end{table}

\clearpage
\section{Supplementary Qualitative Exports}
\label{app:visualization}
\subsection{Illustrative Skeleton Outputs}
\label{app:vis_bench}

We show the available qualitative exports here, with RGB images, event renderings, reference skeletons, and method outputs. These exports retain their original renderer labels. 

\begin{figure}[!htbp]
    \centering

    \includegraphics[width=1.0\linewidth]
    {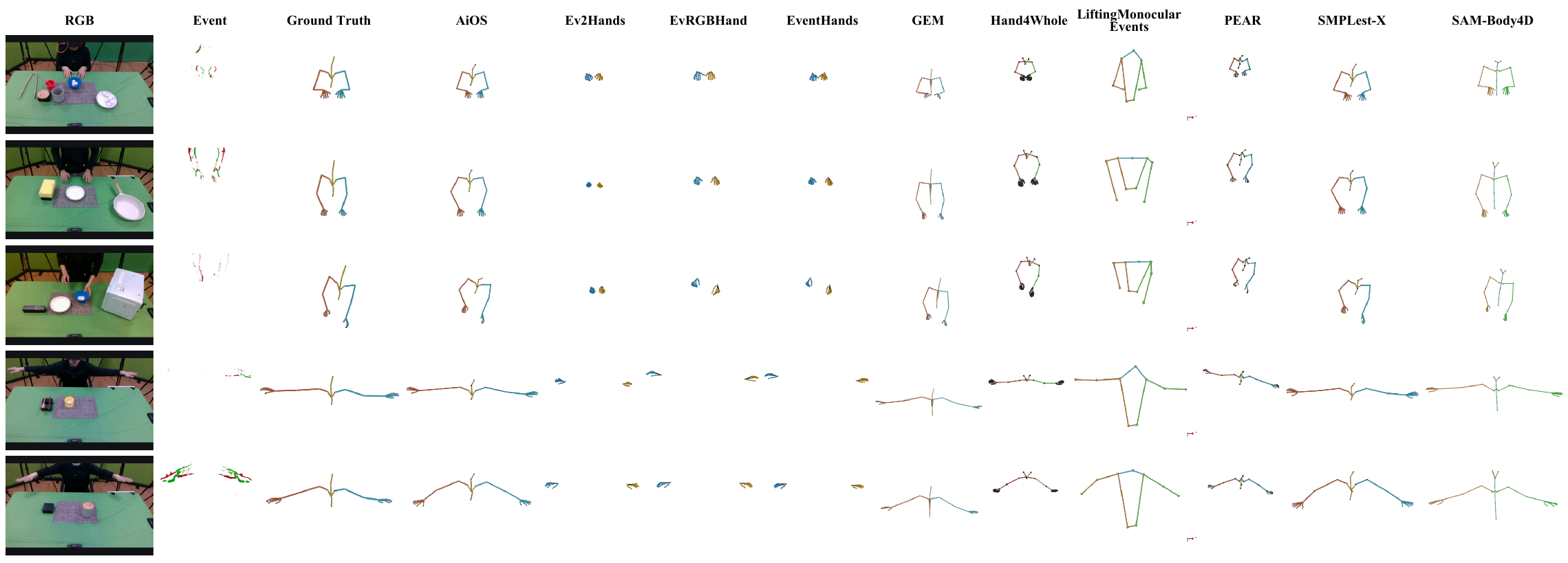}

    \vspace{4pt} %

    \includegraphics[width=1.0\linewidth]
    {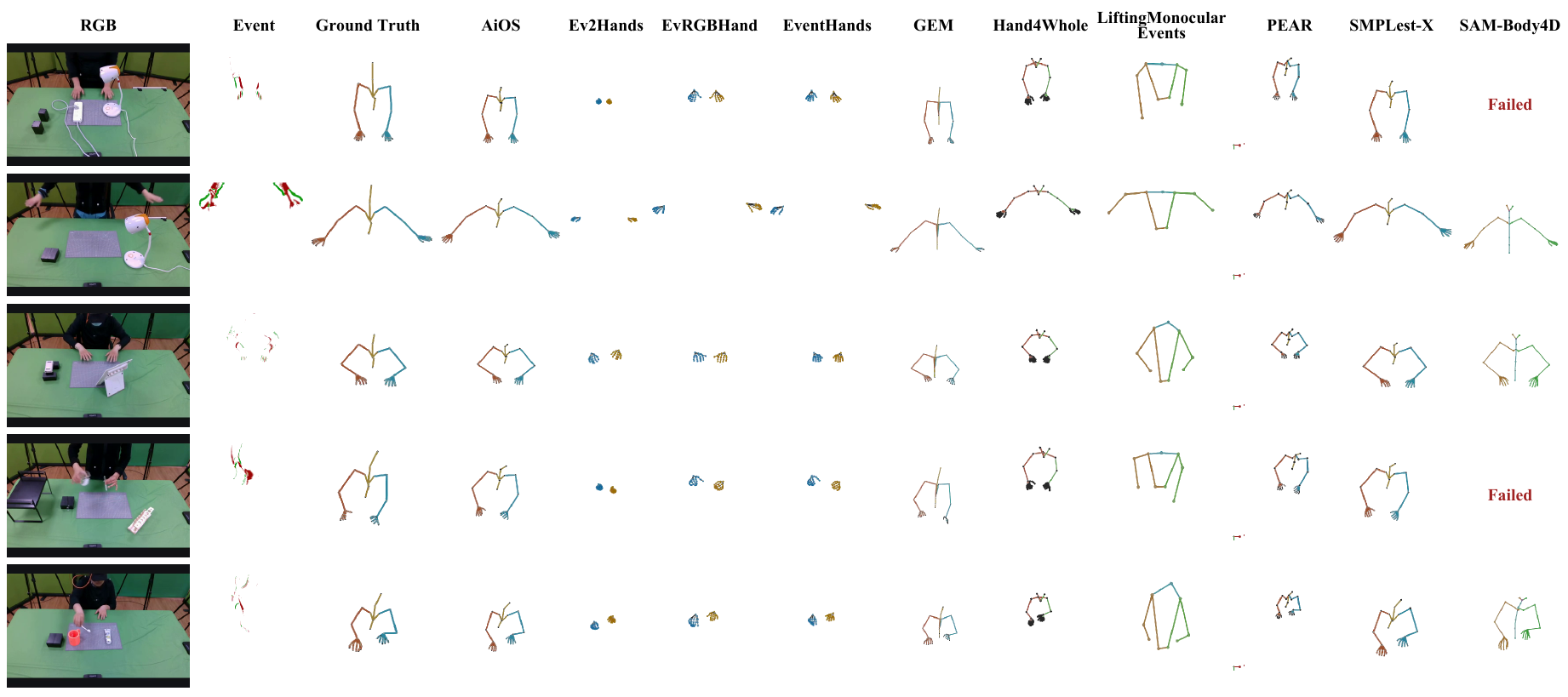}

    \caption{Additional qualitative skeleton exports with RGB and event context. Columns use the export's method names and anatomical outputs; they should not be interpreted as a common 57-node quantitative comparison. Further examples from the archived method-output visualization are shown below.}
    \label{fig:app-benchmarkSkeleton}
\end{figure}

\subsection{Visualization of EvUBody-Interact}
\label{app:vis_interact}

The Interact panels place APS imagery, DVS renderings, and skeletal annotation visualizations side by side. They demonstrate the available data modalities,

\begin{figure}[!htbp]
\centering

\includegraphics[width=\linewidth]{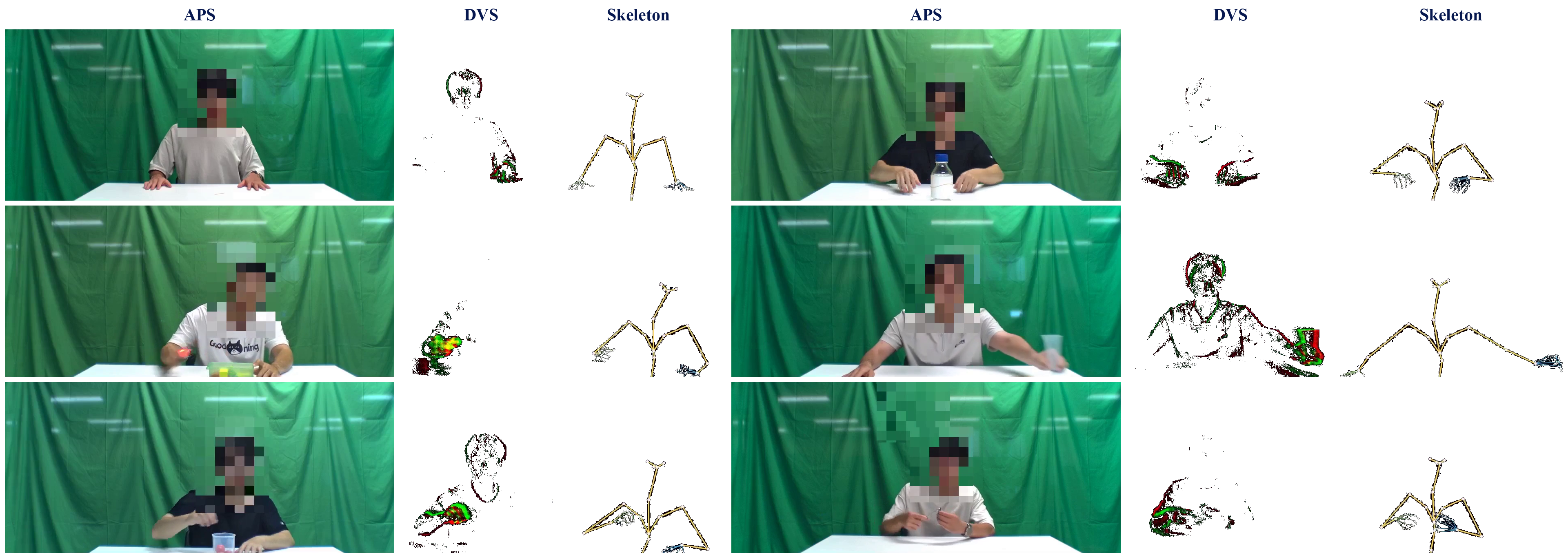}

\caption{Additional Interact capture examples, with APS imagery, DVS renderings, and skeletal annotation visualizations in each panel. These examples illustrate appearance and pose diversity.}
\label{fig:app-EvUBody-Interact}
\end{figure}

\section{Supplementary Quantitative Experiments}
\label{app:supp_quantitative}
\subsection{Interpolation and Historical Extrapolation}
RIFE~\citep{huang2022real} creates internal withheld images from adjacent retained endpoints. SEA-RAFT~\citep{wang2024sea} uses the current and previous retained RGB frames for historical flow extrapolation. The former is an offline input condition; the latter does not access future RGB. Both conditions freeze the sparse-trained reconstruction weights and keep the original retained/withheld masks. 

\vspace{-10pt}

\begin{table}[htbp]
\centering\small
\caption{Frozen-weight input diagnostics on OakInk2 validation. $\Delta$ is the change from Sparse (negative is better). RIFE and SEA-RAFT have different temporal access. }
\label{tab:input_completion}
\begin{tabular*}{\linewidth}{@{\extracolsep{\fill}}lccccc@{}}
\toprule
Method & Sparse & RIFE & SEA-RAFT & $\Delta$ RIFE & $\Delta$ SEA \\
\midrule
GEM-X  & 46.0384 & 45.7480 & 46.1798 & $-0.2904$ & $+0.1413$ \\
AiOS  & 38.0843 & 36.9966 & 38.2149 & $-1.0878$ & $+0.1306$ \\
Hand4Whole++  & 99.3106 & 99.1252 & 100.4067 & $-0.1854$ & $+1.0961$ \\
PEAR  & 72.0086 & 71.3781 & 72.5544 & $-0.6306$ & $+0.5457$ \\
SMPLest-X  & 21.5967 & 20.5500 & 21.2245 & $-1.0466$ & $-0.3721$ \\
EvRGBHand & 46.9812 & 46.6635 & 46.9244 & $-0.3177$ & $-0.0568$ \\
\bottomrule
\end{tabular*}
\end{table}

\paragraph{Boundary and execution effects.}
RIFE holds the final anchor where no future endpoint exists. SEA-RAFT holds the anchor until two real retained observations are available: OakInk2 has 142 bootstrap-held and 84,213 historically extrapolated withheld targets per EV.

\clearpage
\subsection{Detailed Benchmark Results by Exposure and Temporal Subset}
\label{app:detailed_benchmarks}

\subsubsection{Interact: SMPLest-X}
\vspace{-10pt}

\begin{table}[!htbp]
\centering
\small
\setlength{\tabcolsep}{2pt}
\caption{Interact test set: SMPLest-X. Absolute and aligned errors by exposure and temporal subset (mm). }
\label{tab:detail_interact_smplestx_57_test}
\begin{tabular*}{\linewidth}{@{\extracolsep{\fill}}llrrrrrrr@{}}
\toprule
EV & Subset & MPJPE & PA & Body & Left & Right & Left PA & Right PA \\
\midrule
-3 & All & 44.813 & 21.835 & 48.303 & 41.301 & 45.833 & 7.215 & 7.642 \\
-3 & Retained & 43.636 & 20.781 & 47.984 & 40.171 & 43.996 & 7.190 & 7.607 \\
-3 & Hidden & 45.399 & 22.359 & 48.462 & 41.864 & 46.746 & 7.227 & 7.659 \\
\midrule
-2 & All & 43.407 & 21.200 & 47.362 & 39.959 & 44.029 & 7.136 & 7.526 \\
-2 & Retained & 42.181 & 20.125 & 47.022 & 38.771 & 42.134 & 7.109 & 7.490 \\
-2 & Hidden & 44.016 & 21.734 & 47.531 & 40.550 & 44.972 & 7.150 & 7.544 \\
\midrule
-1 & All & 43.045 & 20.834 & 46.994 & 39.650 & 43.620 & 7.103 & 7.471 \\
-1 & Retained & 41.718 & 19.735 & 46.594 & 38.349 & 41.605 & 7.076 & 7.434 \\
-1 & Hidden & 43.705 & 21.381 & 47.192 & 40.297 & 44.622 & 7.117 & 7.489 \\
\midrule
0 & All & 42.791 & 20.697 & 46.733 & 39.377 & 43.388 & 7.073 & 7.432 \\
0 & Retained & 41.492 & 19.593 & 46.351 & 38.102 & 41.412 & 7.044 & 7.393 \\
0 & Hidden & 43.436 & 21.246 & 46.924 & 40.010 & 44.371 & 7.087 & 7.451 \\
\midrule
+1 & All & 43.098 & 20.785 & 46.622 & 39.871 & 43.807 & 7.077 & 7.420 \\
+1 & Retained & 41.778 & 19.686 & 46.221 & 38.574 & 41.809 & 7.048 & 7.381 \\
+1 & Hidden & 43.754 & 21.331 & 46.821 & 40.516 & 44.801 & 7.091 & 7.439 \\
\midrule
+2 & All & 44.020 & 21.710 & 47.380 & 40.695 & 44.946 & 7.247 & 7.657 \\
+2 & Retained & 42.705 & 20.643 & 46.974 & 39.398 & 42.962 & 7.223 & 7.620 \\
+2 & Hidden & 44.675 & 22.240 & 47.582 & 41.340 & 45.933 & 7.259 & 7.675 \\
\midrule
+3 & All & 48.230 & 24.596 & 48.707 & 45.158 & 50.961 & 7.765 & 8.277 \\
+3 & Retained & 47.046 & 23.630 & 48.346 & 44.007 & 49.157 & 7.746 & 8.252 \\
+3 & Hidden & 48.819 & 25.076 & 48.887 & 45.731 & 51.858 & 7.775 & 8.289 \\
\bottomrule
\end{tabular*}
\end{table}

\clearpage
\subsubsection{Interact: AiOS}
\vspace{-10pt}

\begin{table}[!htbp]
\centering
\small
\setlength{\tabcolsep}{2pt}
\caption{Interact test set: AiOS. Absolute and aligned errors by exposure and temporal subset (mm).}
\label{tab:detail_interact_aios_57_test}
\begin{tabular*}{\linewidth}{@{\extracolsep{\fill}}llrrrrrrr@{}}
\toprule
EV & Subset & MPJPE & PA & Body & Left & Right & Left PA & Right PA \\
\midrule
-3 & All & 41.778 & 22.605 & 45.783 & 41.006 & 39.689 & 6.666 & 6.954 \\
-3 & Retained & 39.898 & 21.503 & 45.071 & 39.165 & 36.937 & 6.639 & 6.911 \\
-3 & Hidden & 42.712 & 23.153 & 46.137 & 41.922 & 41.057 & 6.680 & 6.976 \\
\midrule
-2 & All & 40.455 & 21.525 & 44.919 & 39.320 & 38.401 & 6.504 & 6.790 \\
-2 & Retained & 38.514 & 20.377 & 44.185 & 37.418 & 35.560 & 6.476 & 6.742 \\
-2 & Hidden & 41.420 & 22.097 & 45.284 & 40.265 & 39.813 & 6.518 & 6.814 \\
\midrule
-1 & All & 39.812 & 21.000 & 44.323 & 38.510 & 37.892 & 6.426 & 6.718 \\
-1 & Retained & 37.839 & 19.828 & 43.574 & 36.579 & 35.002 & 6.397 & 6.670 \\
-1 & Hidden & 40.794 & 21.583 & 44.695 & 39.471 & 39.330 & 6.441 & 6.742 \\
\midrule
0 & All & 39.180 & 20.527 & 43.778 & 37.427 & 37.649 & 6.361 & 6.676 \\
0 & Retained & 37.169 & 19.328 & 43.019 & 35.449 & 34.711 & 6.330 & 6.627 \\
0 & Hidden & 40.180 & 21.123 & 44.155 & 38.410 & 39.109 & 6.376 & 6.700 \\
\midrule
+1 & All & 39.483 & 20.842 & 43.811 & 38.010 & 37.864 & 6.405 & 6.677 \\
+1 & Retained & 37.486 & 19.659 & 43.054 & 36.064 & 34.932 & 6.374 & 6.628 \\
+1 & Hidden & 40.476 & 21.431 & 44.188 & 38.978 & 39.322 & 6.420 & 6.702 \\
\midrule
+2 & All & 40.037 & 21.588 & 44.283 & 38.521 & 38.522 & 6.645 & 6.829 \\
+2 & Retained & 38.104 & 20.441 & 43.549 & 36.622 & 35.696 & 6.621 & 6.784 \\
+2 & Hidden & 40.999 & 22.159 & 44.648 & 39.465 & 39.927 & 6.657 & 6.852 \\
\midrule
+3 & All & 42.429 & 24.243 & 45.541 & 40.857 & 41.779 & 7.321 & 7.699 \\
+3 & Retained & 40.651 & 23.201 & 44.856 & 39.126 & 39.172 & 7.307 & 7.670 \\
+3 & Hidden & 43.314 & 24.762 & 45.882 & 41.718 & 43.075 & 7.328 & 7.714 \\
\bottomrule
\end{tabular*}
\end{table}

\subsubsection{Interact: GEM-X}
\vspace{-10pt}

\begin{table}[!htbp]
\centering
\small
\setlength{\tabcolsep}{2pt}
\caption{Interact test set: GEM-X. Absolute and aligned errors by exposure and temporal subset (mm). }
\label{tab:detail_interact_gem_57_test}
\begin{tabular*}{\linewidth}{@{\extracolsep{\fill}}llrrrrrrr@{}}
\toprule
EV & Subset & MPJPE & PA & Body & Left & Right & Left PA & Right PA \\
\midrule
-3 & All & 56.443 & 33.153 & 70.268 & 49.082 & 53.928 & 9.891 & 10.426 \\
-3 & Retained & 55.305 & 32.511 & 69.881 & 47.863 & 52.334 & 9.867 & 10.403 \\
-3 & Hidden & 57.008 & 33.472 & 70.461 & 49.687 & 54.720 & 9.903 & 10.437 \\
\midrule
-2 & All & 54.780 & 32.664 & 69.401 & 47.082 & 52.034 & 9.850 & 10.397 \\
-2 & Retained & 53.671 & 32.049 & 69.027 & 45.901 & 50.473 & 9.829 & 10.376 \\
-2 & Hidden & 55.331 & 32.971 & 69.586 & 47.669 & 52.811 & 9.861 & 10.408 \\
\midrule
-1 & All & 54.073 & 32.454 & 68.922 & 46.427 & 51.113 & 9.822 & 10.377 \\
-1 & Retained & 52.975 & 31.850 & 68.553 & 45.260 & 49.563 & 9.801 & 10.357 \\
-1 & Hidden & 54.619 & 32.754 & 69.105 & 47.008 & 51.883 & 9.832 & 10.387 \\
\midrule
0 & All & 53.607 & 32.375 & 68.361 & 45.976 & 50.701 & 9.805 & 10.369 \\
0 & Retained & 52.534 & 31.790 & 68.000 & 44.834 & 49.186 & 9.786 & 10.350 \\
0 & Hidden & 54.141 & 32.666 & 68.540 & 46.543 & 51.454 & 9.814 & 10.379 \\
\midrule
+1 & All & 54.035 & 32.432 & 68.511 & 47.007 & 50.724 & 9.844 & 10.429 \\
+1 & Retained & 52.950 & 31.840 & 68.149 & 45.862 & 49.183 & 9.826 & 10.410 \\
+1 & Hidden & 54.575 & 32.727 & 68.692 & 47.576 & 51.490 & 9.853 & 10.438 \\
\midrule
+2 & All & 56.095 & 33.341 & 68.803 & 50.044 & 53.070 & 9.933 & 10.518 \\
+2 & Retained & 55.031 & 32.771 & 68.437 & 48.948 & 51.539 & 9.916 & 10.500 \\
+2 & Hidden & 56.625 & 33.624 & 68.985 & 50.589 & 53.832 & 9.941 & 10.527 \\
\midrule
+3 & All & 60.204 & 35.238 & 70.651 & 54.483 & 58.462 & 10.181 & 10.834 \\
+3 & Retained & 59.135 & 34.661 & 70.276 & 53.430 & 56.883 & 10.165 & 10.818 \\
+3 & Hidden & 60.735 & 35.524 & 70.838 & 55.006 & 59.247 & 10.188 & 10.842 \\
\bottomrule
\end{tabular*}
\end{table}

\clearpage
\subsubsection{Interact: PEAR }
\vspace{-10pt}

\begin{table}[!htbp]
\centering
\small
\setlength{\tabcolsep}{2pt}
\caption{Interact test set: PEAR. Absolute and aligned errors by exposure and temporal subset (mm).}
\label{tab:detail_interact_pear_57_test}
\begin{tabular*}{\linewidth}{@{\extracolsep{\fill}}llrrrrrrr@{}}
\toprule
EV & Subset & MPJPE & PA & Body & Left & Right & Left PA & Right PA \\
\midrule
-3 & All & 77.349 & 35.105 & 69.515 & 78.557 & 81.737 & 9.381 & 9.660 \\
-3 & Retained & 76.341 & 34.473 & 69.156 & 77.544 & 80.270 & 9.378 & 9.642 \\
-3 & Hidden & 77.850 & 35.420 & 69.694 & 79.061 & 82.466 & 9.383 & 9.668 \\
\midrule
-2 & All & 77.415 & 32.833 & 72.585 & 77.439 & 80.840 & 9.012 & 9.210 \\
-2 & Retained & 76.388 & 32.153 & 72.234 & 76.405 & 79.337 & 9.009 & 9.191 \\
-2 & Hidden & 77.925 & 33.171 & 72.759 & 77.954 & 81.587 & 9.013 & 9.220 \\
\midrule
-1 & All & 76.975 & 31.462 & 73.582 & 76.585 & 79.789 & 8.812 & 8.995 \\
-1 & Retained & 75.892 & 30.732 & 73.211 & 75.516 & 78.183 & 8.808 & 8.976 \\
-1 & Hidden & 77.514 & 31.826 & 73.767 & 77.117 & 80.587 & 8.814 & 9.005 \\
\midrule
0 & All & 81.510 & 30.296 & 79.132 & 80.733 & 83.986 & 8.455 & 8.799 \\
0 & Retained & 80.455 & 29.569 & 78.790 & 79.691 & 82.409 & 8.448 & 8.783 \\
0 & Hidden & 82.035 & 30.658 & 79.303 & 81.251 & 84.770 & 8.458 & 8.807 \\
\midrule
+1 & All & 77.932 & 29.947 & 76.393 & 76.981 & 79.981 & 8.537 & 8.830 \\
+1 & Retained & 76.810 & 29.184 & 76.032 & 75.857 & 78.320 & 8.532 & 8.811 \\
+1 & Hidden & 78.489 & 30.326 & 76.573 & 77.541 & 80.807 & 8.539 & 8.839 \\
\midrule
+2 & All & 80.916 & 31.536 & 78.502 & 80.521 & 83.037 & 8.671 & 9.100 \\
+2 & Retained & 79.889 & 30.811 & 78.171 & 79.474 & 81.530 & 8.667 & 9.082 \\
+2 & Hidden & 81.427 & 31.897 & 78.666 & 81.041 & 83.786 & 8.673 & 9.110 \\
\midrule
+3 & All & 85.954 & 37.017 & 76.598 & 86.788 & 91.804 & 9.122 & 9.897 \\
+3 & Retained & 85.155 & 36.436 & 76.330 & 85.949 & 90.664 & 9.119 & 9.886 \\
+3 & Hidden & 86.352 & 37.305 & 76.731 & 87.205 & 92.371 & 9.124 & 9.903 \\
\bottomrule
\end{tabular*}
\end{table}

\subsubsection{Interact: Hand4Whole++ }
\vspace{-10pt}

\begin{table}[!htbp]
\centering
\small
\setlength{\tabcolsep}{2pt}
\caption{Interact test set: Hand4Whole++. Absolute and aligned errors by exposure and temporal subset (mm). }
\label{tab:detail_interact_hand4whole_57_test}
\begin{tabular*}{\linewidth}{@{\extracolsep{\fill}}llrrrrrrr@{}}
\toprule
EV & Subset & MPJPE & PA & Body & Left & Right & Left PA & Right PA \\
\midrule
-3 & All & 94.756 & 32.844 & 87.583 & 96.352 & 98.284 & 12.086 & 13.017 \\
-3 & Retained & 93.701 & 32.089 & 87.299 & 95.322 & 96.652 & 12.078 & 13.012 \\
-3 & Hidden & 95.281 & 33.220 & 87.724 & 96.864 & 99.095 & 12.091 & 13.019 \\
\midrule
-2 & All & 65.166 & 29.342 & 61.226 & 65.753 & 67.393 & 12.251 & 13.370 \\
-2 & Retained & 63.912 & 28.505 & 60.815 & 64.539 & 65.497 & 12.245 & 13.364 \\
-2 & Hidden & 65.790 & 29.758 & 61.431 & 66.357 & 68.336 & 12.254 & 13.373 \\
\midrule
-1 & All & 55.252 & 28.140 & 52.631 & 55.148 & 57.230 & 12.430 & 13.561 \\
-1 & Retained & 53.913 & 27.272 & 52.171 & 53.858 & 55.212 & 12.423 & 13.556 \\
-1 & Hidden & 55.919 & 28.571 & 52.859 & 55.790 & 58.233 & 12.433 & 13.563 \\
\midrule
0 & All & 53.161 & 27.789 & 50.867 & 52.669 & 55.291 & 12.610 & 13.529 \\
0 & Retained & 51.773 & 26.909 & 50.374 & 51.336 & 53.209 & 12.604 & 13.526 \\
0 & Hidden & 53.851 & 28.227 & 51.113 & 53.332 & 56.327 & 12.613 & 13.531 \\
\midrule
+1 & All & 53.409 & 27.900 & 50.887 & 53.091 & 55.529 & 12.588 & 13.577 \\
+1 & Retained & 52.030 & 27.020 & 50.403 & 51.762 & 53.461 & 12.583 & 13.572 \\
+1 & Hidden & 54.095 & 28.338 & 51.128 & 53.752 & 56.556 & 12.591 & 13.579 \\
\midrule
+2 & All & 53.710 & 28.630 & 52.121 & 52.678 & 55.877 & 12.736 & 13.747 \\
+2 & Retained & 52.365 & 27.793 & 51.648 & 51.384 & 53.858 & 12.732 & 13.742 \\
+2 & Hidden & 54.379 & 29.046 & 52.356 & 53.322 & 56.880 & 12.738 & 13.749 \\
\midrule
+3 & All & 83.774 & 34.814 & 79.080 & 84.487 & 86.415 & 12.882 & 14.021 \\
+3 & Retained & 82.709 & 34.128 & 78.719 & 83.464 & 84.804 & 12.882 & 14.013 \\
+3 & Hidden & 84.304 & 35.155 & 79.260 & 84.996 & 87.216 & 12.883 & 14.025 \\
\bottomrule
\end{tabular*}
\end{table}
\clearpage
\subsubsection{Interact: EvRGBHand}
\vspace{-10pt}

\begin{table}[!htbp]
\centering
\small
\setlength{\tabcolsep}{2pt}
\caption{Interact test set: EvRGBHand. Absolute and aligned errors by exposure and temporal subset (mm).}
\label{tab:detail_interact_evrgbhand_57_test}
\begin{tabular*}{\linewidth}{@{\extracolsep{\fill}}llrrrrrrr@{}}
\toprule
EV & Subset & MPJPE & PA & Body & Left & Right & Left PA & Right PA \\
\midrule
-3 & All & 68.391 & 35.997 & 68.783 & 67.163 & 69.338 & 10.602 & 11.041 \\
-3 & Retained & 67.634 & 35.691 & 68.534 & 66.311 & 68.314 & 10.583 & 11.048 \\
-3 & Hidden & 68.767 & 36.149 & 68.907 & 67.587 & 69.847 & 10.611 & 11.038 \\
\midrule
-2 & All & 67.461 & 35.671 & 69.490 & 65.521 & 67.951 & 10.520 & 10.953 \\
-2 & Retained & 66.704 & 35.363 & 69.245 & 64.662 & 66.932 & 10.500 & 10.960 \\
-2 & Hidden & 67.837 & 35.824 & 69.612 & 65.948 & 68.458 & 10.529 & 10.950 \\
\midrule
-1 & All & 67.461 & 35.636 & 70.556 & 65.282 & 67.429 & 10.506 & 10.938 \\
-1 & Retained & 66.704 & 35.326 & 70.309 & 64.418 & 66.413 & 10.486 & 10.946 \\
-1 & Hidden & 67.838 & 35.790 & 70.679 & 65.712 & 67.934 & 10.516 & 10.935 \\
\midrule
0 & All & 68.456 & 35.623 & 72.488 & 66.274 & 67.757 & 10.499 & 10.951 \\
0 & Retained & 67.696 & 35.314 & 72.241 & 65.402 & 66.744 & 10.480 & 10.960 \\
0 & Hidden & 68.833 & 35.776 & 72.611 & 66.707 & 68.261 & 10.508 & 10.947 \\
\midrule
+1 & All & 69.675 & 35.690 & 73.706 & 67.943 & 68.528 & 10.515 & 10.994 \\
+1 & Retained & 68.920 & 35.381 & 73.467 & 67.074 & 67.519 & 10.496 & 11.004 \\
+1 & Hidden & 70.050 & 35.843 & 73.824 & 68.375 & 69.030 & 10.525 & 10.989 \\
\midrule
+2 & All & 70.528 & 36.169 & 73.950 & 69.257 & 69.356 & 10.591 & 11.059 \\
+2 & Retained & 69.794 & 35.879 & 73.711 & 68.423 & 68.367 & 10.571 & 11.070 \\
+2 & Hidden & 70.893 & 36.313 & 74.068 & 69.671 & 69.848 & 10.601 & 11.053 \\
\midrule
+3 & All & 77.084 & 37.170 & 76.410 & 77.632 & 77.016 & 11.009 & 11.373 \\
+3 & Retained & 76.330 & 36.882 & 76.156 & 76.795 & 75.988 & 10.991 & 11.382 \\
+3 & Hidden & 77.458 & 37.312 & 76.535 & 78.049 & 77.527 & 11.018 & 11.369 \\
\bottomrule
\end{tabular*}
\end{table}

\subsubsection{Interact: Ev2Hands }
\vspace{-10pt}

\begin{table}[!htbp]
\centering
\small
\setlength{\tabcolsep}{2pt}
\caption{Interact test set: Ev2Hands. Absolute and aligned errors by exposure and temporal subset (mm). Because its input only includes event streams and not RGB images, there is no experimental data available for different EV values.}
\vspace{3pt}
\label{tab:detail_interact_ev2hands_57_test}
\begin{tabular*}{\linewidth}{@{\extracolsep{\fill}}llrrrrrrr@{}}
\toprule
EV & Subset & MPJPE & PA & Body & Left & Right & Left PA & Right PA \\
\midrule
Event & All & 119.027 & 63.069 & 85.973 & 133.723 & 127.943 & 11.313 & 14.148 \\
Event & Retained & 118.957 & 63.028 & 86.001 & 133.758 & 127.695 & 11.305 & 14.141 \\
Event & Hidden & 119.063 & 63.090 & 85.958 & 133.705 & 128.066 & 11.317 & 14.151 \\
\bottomrule
\end{tabular*}
\end{table}

\subsubsection{Interact: EventHands}
\vspace{-10pt}

\begin{table}[!htbp]
\centering
\small
\setlength{\tabcolsep}{2pt}
\caption{Interact test set: EventHands. Absolute and aligned errors by exposure and temporal subset (mm). Because its input only includes event streams and not RGB images, there is no experimental data available for different EV values.}
\vspace{3pt}
\label{tab:detail_interact_eventhands_57_test}
\begin{tabular*}{\linewidth}{@{\extracolsep{\fill}}llrrrrrrr@{}}
\toprule
EV & Subset & MPJPE & PA & Body & Left & Right & Left PA & Right PA \\
\midrule
Event & All & 97.662 & 51.895 & 76.036 & 109.034 & 101.736 & 10.615 & 11.200 \\
Event & Retained & 97.622 & 51.706 & 76.117 & 109.010 & 101.594 & 10.613 & 11.205 \\
Event & Hidden & 97.682 & 51.989 & 75.996 & 109.046 & 101.807 & 10.616 & 11.198 \\
\bottomrule
\end{tabular*}
\end{table}

\clearpage
\subsubsection{Interact: LME }
To clarify, on EvUBody-OakInk2, LME uses the original 13-joint body model and is evaluated on body joints only. On EvUBody-Interact, we extend its marginal-heatmap prediction heads to jointly predict 57 body–hand nodes, initializing compatible parameters from the body model and training the adapted network using events only.
\vspace{-10pt}

\begin{table}[!htbp]
\centering
\small
\setlength{\tabcolsep}{2pt}
\caption{Interact test set: LME. Absolute and aligned errors by exposure and temporal subset (mm). Because its input only includes event streams and not RGB images, there is no experimental data available for different EV values.}
\vspace{3pt}
\label{tab:detail_interact_lme_57_test}
\begin{tabular*}{\linewidth}{@{\extracolsep{\fill}}llrrrrrrr@{}}
\toprule
EV & Subset & MPJPE & PA & Body & Left & Right & Left PA & Right PA \\
\midrule
Event & All & 99.009 & 51.033 & 81.695 & 110.840 & 99.545 & 11.831 & 12.546 \\
Event & Retained & 98.793 & 50.826 & 81.642 & 110.771 & 99.067 & 11.831 & 12.536 \\
Event & Hidden & 99.116 & 51.136 & 81.721 & 110.874 & 99.782 & 11.831 & 12.550 \\
\bottomrule
\end{tabular*}
\end{table}

\subsubsection{Interact: SAM-Body4D}
\vspace{-10pt}

\begin{table}[!htbp]
\centering
\small
\setlength{\tabcolsep}{2pt}
\caption{Interact test set: SAM-Body4D. Absolute and aligned errors by exposure and temporal subset (mm). }
\label{tab:detail_interact_sambody4d_57_test}
\begin{tabular*}{\linewidth}{@{\extracolsep{\fill}}llrrrrrrr@{}}
\toprule
EV & Subset & MPJPE & PA & Body & Left & Right & Left PA & Right PA \\
\midrule
-3 & All & 158.890 & 51.382 & 181.549 & 151.528 & 150.067 & 12.759 & 13.484 \\
-3 & Retained & 158.234 & 50.885 & 181.398 & 150.807 & 149.114 & 12.757 & 13.482 \\
-3 & Hidden & 159.216 & 51.630 & 181.624 & 151.886 & 150.540 & 12.759 & 13.485 \\
\midrule
-2 & All & 163.196 & 49.811 & 186.980 & 153.919 & 155.485 & 12.747 & 13.477 \\
-2 & Retained & 162.557 & 49.288 & 186.842 & 153.204 & 154.562 & 12.745 & 13.475 \\
-2 & Hidden & 163.514 & 50.072 & 187.049 & 154.274 & 155.944 & 12.748 & 13.478 \\
\midrule
-1 & All & 165.379 & 49.097 & 189.545 & 155.126 & 158.370 & 12.759 & 13.485 \\
-1 & Retained & 164.757 & 48.556 & 189.416 & 154.425 & 157.475 & 12.757 & 13.483 \\
-1 & Hidden & 165.688 & 49.366 & 189.609 & 155.475 & 158.814 & 12.759 & 13.486 \\
\midrule
0 & All & 163.750 & 48.248 & 188.394 & 151.452 & 158.444 & 12.913 & 13.572 \\
0 & Retained & 163.137 & 47.691 & 188.274 & 150.744 & 157.576 & 12.911 & 13.570 \\
0 & Hidden & 164.054 & 48.525 & 188.454 & 151.804 & 158.876 & 12.913 & 13.573 \\
\midrule
+1 & All & 165.708 & 49.088 & 191.275 & 153.883 & 159.270 & 12.817 & 13.546 \\
+1 & Retained & 165.079 & 48.547 & 191.139 & 153.158 & 158.387 & 12.816 & 13.545 \\
+1 & Hidden & 166.020 & 49.358 & 191.342 & 154.244 & 159.709 & 12.818 & 13.547 \\
\midrule
+2 & All & 159.654 & 54.070 & 189.656 & 145.309 & 152.570 & 12.833 & 13.606 \\
+2 & Retained & 158.985 & 53.611 & 189.493 & 144.536 & 151.642 & 12.832 & 13.604 \\
+2 & Hidden & 159.988 & 54.298 & 189.736 & 145.694 & 153.032 & 12.834 & 13.606 \\
\midrule
+3 & All & 161.839 & 59.877 & 197.024 & 150.590 & 147.955 & 12.894 & 13.679 \\
+3 & Retained & 161.231 & 59.464 & 196.894 & 149.918 & 147.071 & 12.894 & 13.678 \\
+3 & Hidden & 162.141 & 60.082 & 197.088 & 150.925 & 148.395 & 12.895 & 13.680 \\
\bottomrule
\end{tabular*}
\end{table}

\clearpage
\subsubsection{Interact: Ours}
\vspace{-10pt}

\begin{table}[!htbp]
\centering
\small
\setlength{\tabcolsep}{2pt}
\caption{Interact test set: Ours. Absolute and aligned errors by exposure and temporal subset (mm).} 
\label{tab:detail_interact_ours_57_test}
\begin{tabular*}{\linewidth}{@{\extracolsep{\fill}}llrrrrrrr@{}}
\toprule
EV & Subset & MPJPE & PA & Body & Left & Right & Left PA & Right PA \\
\midrule
-3 & All & 40.095 & 23.056 & 44.075 & 36.368 & 40.977 & 7.795 & 8.184 \\
-3 & Retained & 38.425 & 22.093 & 43.448 & 34.372 & 38.891 & 7.750 & 8.123 \\
-3 & Hidden & 40.925 & 23.535 & 44.387 & 37.361 & 42.015 & 7.817 & 8.214 \\
\midrule
-2 & All & 38.410 & 22.389 & 42.358 & 35.003 & 38.998 & 7.745 & 8.142 \\
-2 & Retained & 36.690 & 21.391 & 41.718 & 32.938 & 36.851 & 7.700 & 8.082 \\
-2 & Hidden & 39.265 & 22.885 & 42.676 & 36.030 & 40.065 & 7.768 & 8.172 \\
\midrule
-1 & All & 37.756 & 22.112 & 41.707 & 34.624 & 38.066 & 7.709 & 8.129 \\
-1 & Retained & 36.008 & 21.099 & 41.059 & 32.533 & 35.875 & 7.664 & 8.068 \\
-1 & Hidden & 38.625 & 22.616 & 42.030 & 35.664 & 39.155 & 7.731 & 8.160 \\
\midrule
0 & All & 37.809 & 22.218 & 41.870 & 34.748 & 37.969 & 7.657 & 8.123 \\
0 & Retained & 36.057 & 21.207 & 41.221 & 32.652 & 35.774 & 7.612 & 8.059 \\
0 & Hidden & 38.680 & 22.721 & 42.193 & 35.790 & 39.061 & 7.679 & 8.154 \\
\midrule
+1 & All & 37.665 & 22.072 & 41.345 & 34.611 & 38.090 & 7.693 & 8.121 \\
+1 & Retained & 35.924 & 21.057 & 40.694 & 32.530 & 35.912 & 7.649 & 8.057 \\
+1 & Hidden & 38.531 & 22.577 & 41.668 & 35.647 & 39.174 & 7.715 & 8.152 \\
\midrule
+2 & All & 40.764 & 23.396 & 43.889 & 37.543 & 41.753 & 7.885 & 8.273 \\
+2 & Retained & 39.150 & 22.455 & 43.283 & 35.601 & 39.746 & 7.845 & 8.213 \\
+2 & Hidden & 41.567 & 23.864 & 44.191 & 38.508 & 42.752 & 7.906 & 8.303 \\
\midrule
+3 & All & 48.098 & 26.897 & 45.457 & 46.733 & 51.349 & 8.454 & 9.016 \\
+3 & Retained & 46.704 & 26.077 & 44.909 & 45.063 & 49.627 & 8.413 & 8.960 \\
+3 & Hidden & 48.791 & 27.305 & 45.730 & 47.563 & 52.206 & 8.475 & 9.044 \\
\bottomrule
\end{tabular*}
\end{table}

\clearpage
\section{Supplementary Exposure Estimates on EvUBody-OakInk2}
\label{app:oakink_supplement}

\paragraph{Evaluation scope and perturbations.}
Table~\ref{tab:oakink_supp_exposure_joint} reports conditional estimates for joint RGB and event-count perturbations on EvUBody-OakInk2 validation at withheld-RGB timestamps ($k=3$, phase zero). MPJPE and PA-MPJPE cover the 57-node representation; PA uses one similarity alignment per frame. Errors are in mm; lower is better. 

\begin{table}[!htbp]
\centering\small
\setlength{\tabcolsep}{2pt}
\caption{Joint RGB and event-count perturbations at withheld-RGB timestamps on EvUBody-OakInk2 validation. Both metrics cover 57 nodes and are in mm.}
\label{tab:oakink_supp_exposure_joint}

\textbf{(a) MPJPE}\par\smallskip
\begin{tabular*}{\linewidth}{@{\extracolsep{\fill}}lrrrrrrr@{}}
\toprule
Configuration & EV$-3$ & EV$-2$ & EV$-1$ & EV0 & EV$+1$ & EV$+2$ & EV$+3$ \\
\midrule
RGB only & 24.75 & 24.36 & 23.95 & 23.40 & 23.44 & 24.28 & 27.70 \\
Without global events & 24.24 & 23.08 & 22.61 & 22.16 & 23.11 & 23.67 & 27.69 \\
Without hand events & 24.55 & 23.46 & 23.13 & 22.24 & 22.61 & 23.23 & 27.10 \\
Concatenation fusion & 25.54 & 24.51 & 23.97 & 23.09 & 23.67 & 24.02 & 27.40 \\
Without hand refinement & 24.78 & 23.77 & 23.41 & 22.46 & 23.36 & 23.96 & 28.02 \\
\midrule
Full model & \textbf{23.30} & \textbf{22.50} & \textbf{22.08} & \textbf{20.97} & \textbf{21.79} & \textbf{22.45} & \textbf{26.21} \\
\bottomrule
\end{tabular*}
\par\medskip
\textbf{(b) PA-MPJPE}\par\smallskip
\begin{tabular*}{\linewidth}{@{\extracolsep{\fill}}lrrrrrrr@{}}
\toprule
Configuration & EV$-3$ & EV$-2$ & EV$-1$ & EV0 & EV$+1$ & EV$+2$ & EV$+3$ \\
\midrule
RGB only & 15.32 & 15.05 & 14.78 & 14.53 & 14.55 & 14.82 & 16.77 \\
Without global events & 14.88 & \textbf{14.14} & \textbf{13.88} & 13.59 & 13.82 & 14.43 & 16.38 \\
Without hand events & 14.85 & 14.24 & 14.08 & 13.73 & 13.84 & 14.15 & \textbf{16.07} \\
Concatenation fusion & 15.20 & 14.45 & 14.30 & 13.94 & 14.08 & 14.43 & 16.51 \\
Without hand refinement & 14.99 & 14.30 & 14.13 & 13.76 & 14.00 & 14.26 & 16.35 \\
\midrule
Full model & \textbf{14.74} & 14.21 & 13.94 & \textbf{13.57} & \textbf{13.81} & \textbf{14.13} & 16.18 \\
\bottomrule
\end{tabular*}
\end{table}

\section{Supplementary Results on EvUBody-Interact}
\label{app:interact_supplement}

\subsection{Retained- and Withheld-RGB Timestamps}

\begin{table}[!htbp]
\centering\small
\setlength{\tabcolsep}{3pt}
\caption{EV0 errors over all, retained-RGB (Ret.), and withheld-RGB (With.) timestamps on EvUBody-Interact test. M denotes MPJPE and PA denotes overall PA-MPJPE.  }
\label{tab:interact_supp_timestamps}
\begin{tabular*}{\linewidth}{@{\extracolsep{\fill}}lrrrrrr@{}}
\toprule
Configuration & All M & All PA & Ret. M & Ret. PA & With. M & With. PA \\
\midrule
RGB only  & 41.13 & 25.19 & 39.80 & 24.50 & 41.79 & 25.54 \\
Without global events  & 39.08 & 23.05 & 37.87 & 22.39 & 39.68 & 23.38 \\
Without hand events  & 38.90 & 23.94 & 37.91 & 23.40 & 39.39 & 24.20 \\
Concatenation fusion  & 38.57 & 24.24 & 37.50 & 23.63 & 39.10 & 24.53 \\
Without hand refinement  & 38.09 & 22.83 & 37.13 & 22.26 & \textbf{38.57} & 23.11 \\
\midrule
Full model & \textbf{37.81} & \textbf{22.22} & \textbf{36.06} & \textbf{21.21} & 38.68 & \textbf{22.72} \\
\bottomrule
\end{tabular*}
\end{table}

\clearpage
\subsection{RGB-Only Exposure Perturbations}
\label{app:interact_supp_rgb_exposure}
The \texttt{rgb\_only} exposure mode perturbs RGB while keeping events and annotations fixed. This mode name is distinct from the RGB-only model configuration. Both panels evaluate withheld-RGB timestamps (shown in Table~\ref{tab:interact_supp_exposure_rgb}).

\begin{table}[!htbp]
\centering\small
\setlength{\tabcolsep}{2pt}
\caption{RGB-only exposure perturbations at withheld-RGB timestamps on EvUBody-Interact test. Both metrics cover the 57-node representation; events and annotations remain fixed.}
\label{tab:interact_supp_exposure_rgb}
\textbf{(a) MPJPE}\par\smallskip
\begin{tabular*}{\linewidth}{@{\extracolsep{\fill}}lrrrrrrr@{}}
\toprule
Configuration & EV$-3$ & EV$-2$ & EV$-1$ & EV0 & EV$+1$ & EV$+2$ & EV$+3$ \\
\midrule
RGB only  & 44.75 & 43.51 & 42.55 & 41.79 & 41.68 & 42.65 & 48.01 \\
Without global events  & 41.70 & 40.53 & 40.06 & 39.68 & 39.70 & 40.80 & 45.53 \\
Without hand events  & 41.82 & 40.56 & 39.91 & 39.39 & 39.33 & 40.09 & 44.83 \\
Concatenation fusion  & 42.24 & 40.99 & 40.00 & 39.10 & 39.23 & 40.24 & 45.00 \\
Without hand refinement  & \textbf{40.06} & \textbf{38.78} & \textbf{38.50} & \textbf{38.57} & 38.74 & \textbf{39.61} & \textbf{44.78} \\
\midrule
Full model & 40.93 & 39.27 & 38.63 & 38.68 & \textbf{38.53} & 41.57 & 48.79 \\
\bottomrule
\end{tabular*}
\par\medskip
\textbf{(b) PA-MPJPE}\par\smallskip
\begin{tabular*}{\linewidth}{@{\extracolsep{\fill}}lrrrrrrr@{}}
\toprule
Configuration & EV$-3$ & EV$-2$ & EV$-1$ & EV0 & EV$+1$ & EV$+2$ & EV$+3$ \\
\midrule
RGB only  & 26.71 & 26.19 & 25.86 & 25.54 & 25.40 & 26.13 & 28.78 \\
Without global events  & 24.63 & 24.09 & 23.73 & 23.38 & 23.49 & 24.45 & 27.32 \\
Without hand events  & 25.65 & 25.01 & 24.63 & 24.20 & 24.04 & 24.72 & 27.42 \\
Concatenation fusion  & 25.95 & 25.41 & 25.02 & 24.53 & 24.55 & 25.38 & 28.25 \\
Without hand refinement  & 24.33 & 23.79 & 23.46 & 23.11 & 23.07 & 23.88 & \textbf{26.58} \\
\midrule
Full model & \textbf{23.54} & \textbf{22.89} & \textbf{22.62} & \textbf{22.72} & \textbf{22.58} & \textbf{23.86} & 27.31 \\
\bottomrule
\end{tabular*}
\end{table}

\subsection{Joint RGB and Event-Count Perturbations}
\label{app:interact_supp_joint_exposure}
The \texttt{rgb\_and\_event} mode additionally applies RGB-matched exposure perturbations to event-count channels. RGB-only model results are unchanged between the two modes because that model does not consume events. Both panels evaluate withheld-RGB timestamps (shown in Table~\ref{tab:interact_supp_exposure_joint}). 

\begin{table}[!htbp]
\centering\small
\setlength{\tabcolsep}{2pt}
\caption{Joint RGB and event-count perturbations at withheld-RGB timestamps on EvUBody-Interact test. Both metrics cover the 57-node representation.}
\label{tab:interact_supp_exposure_joint}
\textbf{(a) MPJPE}\par\smallskip
\begin{tabular*}{\linewidth}{@{\extracolsep{\fill}}lrrrrrrr@{}}
\toprule
Configuration & EV$-3$ & EV$-2$ & EV$-1$ & EV0 & EV$+1$ & EV$+2$ & EV$+3$ \\
\midrule
RGB only  & 44.75 & 43.51 & 42.55 & 41.79 & 41.68 & 42.65 & 48.01 \\
Without global events  & 45.23 & 44.00 & 43.52 & 39.68 & 43.09 & 44.00 & 48.45 \\
Without hand events  & 44.08 & 42.90 & 42.34 & 39.39 & 42.04 & 42.82 & 47.47 \\
Concatenation fusion  & 45.47 & 44.26 & 43.17 & 39.10 & 42.27 & 43.22 & 47.74 \\
Without hand refinement  & \textbf{42.90} & \textbf{41.58} & 41.29 & \textbf{38.57} & 41.58 & \textbf{42.37} & \textbf{47.46} \\
\midrule
Full model & 43.78 & 41.84 & \textbf{40.99} & 38.68 & \textbf{40.74} & 42.99 & 48.81 \\
\bottomrule
\end{tabular*}
\par\medskip
\textbf{(b) PA-MPJPE}\par\smallskip
\begin{tabular*}{\linewidth}{@{\extracolsep{\fill}}lrrrrrrr@{}}
\toprule
Configuration & EV$-3$ & EV$-2$ & EV$-1$ & EV0 & EV$+1$ & EV$+2$ & EV$+3$ \\
\midrule
RGB only  & 26.71 & 26.19 & 25.86 & 25.54 & 25.40 & 26.13 & 28.78 \\
Without global events  & 27.18 & 26.61 & 26.16 & 23.38 & 25.62 & 26.43 & 28.93 \\
Without hand events  & 26.50 & 25.87 & 25.48 & 24.20 & 24.92 & 25.66 & 28.39 \\
Concatenation fusion  & 28.84 & 28.26 & 27.78 & 24.53 & 27.11 & 27.89 & 30.66 \\
Without hand refinement  & 26.04 & 25.48 & 25.15 & 23.11 & 24.70 & 25.52 & 28.15 \\
\midrule
Full model & \textbf{24.34} & \textbf{23.68} & \textbf{23.40} & \textbf{22.72} & \textbf{23.24} & \textbf{24.48} & \textbf{27.66} \\
\bottomrule
\end{tabular*}
\end{table}

\section{Lighting-Stratified Ablations on EvUBody-Interact}
\label{app:interact_lighting}

\subsection{Lighting Labels and Split Distribution}
\label{app:interact_lighting_distribution}
Table~\ref{tab:interact_lighting_split} summarizes the distribution
of low-light and non-low-light videos across the
participant-disjoint splits. None of the 627 EvUBody-OakInk2
sequences are low-light.

\begin{table}[htbp]
\centering
\small
\setlength{\tabcolsep}{4pt}
\caption{Distribution of EvUBody-Interact videos by lighting label
and participant-disjoint split. Durations are summed from the
distributed RGB video tracks and reported as hh:mm:ss.}
\label{tab:interact_lighting_split}
\begin{tabular*}{\linewidth}{
    @{\extracolsep{\fill}}lrrrr@{}
}
\toprule
& \multicolumn{2}{c}{Low-light}
& \multicolumn{2}{c}{Non-low-light} \\
\cmidrule(lr){2-3}\cmidrule(l){4-5}
Split & Videos & Duration & Videos & Duration \\
\midrule
Train      & 664 & 02:04:14 & 535 & 01:50:06 \\
Validation &  60 & 00:12:32 & 178 & 00:36:48 \\
Test       & 336 & 01:02:54 &  36 & 00:05:57 \\
\midrule
Total & 1,060 & 03:19:41 & 749 & 02:32:51 \\
\bottomrule
\end{tabular*}
\end{table}

\subsection{Evaluation Scope}
The test set contains 336 low-light videos and 36 non-low-light videos. EV0 represents the raw RGB input, rather than the more common physical lighting level. 
All errors are in mm and lower is better. M and PA denote MPJPE and PA-MPJPE over the 57-node representation (15 body nodes and 21 nodes per hand). Overall PA uses one similarity transform per frame. Body, Left, and Right are absolute regional MPJPE; LPA and RPA independently align each 21-node hand. All denotes all original RGB-aligned timestamps, Ret. denotes timestamps retaining current RGB, and With. denotes timestamps withholding current RGB. Bold marks the lowest displayed value for each metric and condition within the same lighting group.

\subsection{Unperturbed Reconstruction by Lighting Group}
Tables~\ref{tab:interact_lighting_all}--\ref{tab:interact_lighting_timestamps} report EV0 reconstruction for all timestamps and the retained/withheld subsets. In the low-light group, the full model has the lowest overall M and PA in every temporal subset. In the non-low-light group, it has the lowest overall PA. 

\begin{table}[!htbp]
\centering\small
\setlength{\tabcolsep}{2pt}
\caption{EV0 overall and regional errors over all original RGB-aligned timestamps on EvUBody-Interact test, stratified by lighting label. Errors are in mm; bold marks within-group column minima.}
\label{tab:interact_lighting_all}
\textbf{(a) Low-light videos ($n=336$)}\par\smallskip
\begin{tabular*}{\linewidth}{@{\extracolsep{\fill}}lrrrrrrr@{}}
\toprule
Configuration & M & PA & Body & Left & Right & LPA & RPA \\
\midrule
RGB only & 40.12 & 24.69 & 48.00 & 32.70 & 41.90 & 7.92 & 7.94 \\
Without global events & 38.01 & 22.44 & 40.91 & 33.90 & 40.06 & 7.48 & 7.88 \\
Without hand events & 37.89 & 23.39 & 44.02 & 32.54 & 38.87 & \textbf{7.34} & 7.63 \\
Concatenation fusion & 37.56 & 23.77 & 45.85 & \textbf{30.77} & 38.43 & 7.61 & 7.76 \\
Without hand refinement & 37.03 & 22.23 & \textbf{38.39} & 34.29 & 38.81 & 7.71 & \textbf{7.61} \\
\midrule
Full model & \textbf{36.33} & \textbf{21.64} & 40.62 & 32.96 & \textbf{36.63} & 7.52 & 7.98 \\
\bottomrule
\end{tabular*}
\par\medskip
\textbf{(b) Non-low-light videos ($n=36$)}\par\smallskip
\begin{tabular*}{\linewidth}{@{\extracolsep{\fill}}lrrrrrrr@{}}
\toprule
Configuration & M & PA & Body & Left & Right & LPA & RPA \\
\midrule
RGB only & 51.84 & 30.47 & 60.44 & 50.80 & 46.73 & 9.69 & 10.15 \\
Without global events & 50.29 & 29.46 & 53.62 & 52.28 & 45.92 & 9.18 & 10.17 \\
Without hand events & 49.49 & 29.74 & 54.66 & \textbf{49.16} & 46.14 & 9.21 & 10.12 \\
Concatenation fusion & \textbf{49.19} & 29.14 & 54.71 & 49.68 & \textbf{44.76} & 9.48 & 10.21 \\
Without hand refinement & 49.27 & 29.17 & \textbf{51.96} & 51.58 & 45.05 & 9.57 & 9.98 \\
\midrule
Full model & 53.45 & \textbf{28.36} & 55.03 & 53.66 & 52.10 & \textbf{9.13} & \textbf{9.66} \\
\bottomrule
\end{tabular*}

\vspace{-20pt}

\end{table}
\begin{table}[!htbp]
\centering\small
\setlength{\tabcolsep}{2pt}
\caption{EV0 overall and regional errors at withheld-RGB timestamps on EvUBody-Interact test, stratified by lighting label. Errors are in mm; bold marks within-group column minima.}
\label{tab:interact_lighting_withheld}
\textbf{(a) Low-light videos ($n=336$)}\par\smallskip
\begin{tabular*}{\linewidth}{@{\extracolsep{\fill}}lrrrrrrr@{}}
\toprule
Configuration & M & PA & Body & Left & Right & LPA & RPA \\
\midrule
RGB only & 40.73 & 25.02 & 48.21 & 33.38 & 42.75 & 7.94 & 7.98 \\
Without global events & 38.59 & 22.75 & 41.13 & 34.51 & 40.84 & 7.50 & 7.91 \\
Without hand events & 38.36 & 23.64 & 44.21 & 33.05 & 39.50 & \textbf{7.36} & 7.66 \\
Concatenation fusion & 38.07 & 24.06 & 46.06 & \textbf{31.32} & 39.12 & 7.63 & 7.79 \\
Without hand refinement & 37.49 & 22.49 & \textbf{38.58} & 34.75 & 39.45 & 7.74 & \textbf{7.64} \\
\midrule
Full model & \textbf{37.16} & \textbf{22.12} & 40.94 & 33.91 & \textbf{37.72} & 7.54 & 8.01 \\
\bottomrule
\end{tabular*}
\par\medskip
\textbf{(b) Non-low-light videos ($n=36$)}\par\smallskip
\begin{tabular*}{\linewidth}{@{\extracolsep{\fill}}lrrrrrrr@{}}
\toprule
Configuration & M & PA & Body & Left & Right & LPA & RPA \\
\midrule
RGB only & 52.91 & 31.03 & 60.73 & 52.24 & 48.00 & 9.71 & 10.16 \\
Without global events & 51.20 & 29.96 & 53.87 & 53.57 & 46.91 & 9.19 & 10.17 \\
Without hand events & 50.21 & 30.17 & 54.84 & \textbf{50.12} & 46.99 & 9.22 & 10.12 \\
Concatenation fusion & \textbf{49.93} & 29.58 & 54.93 & 50.69 & \textbf{45.58} & 9.50 & 10.22 \\
Without hand refinement & 49.96 & 29.60 & \textbf{52.15} & 52.49 & 45.88 & 9.59 & 9.99 \\
\midrule
Full model & 54.68 & \textbf{29.07} & 55.40 & 55.62 & 53.22 & \textbf{9.14} & \textbf{9.68} \\
\bottomrule
\end{tabular*}

\vspace{-20pt}

\end{table}
\begin{table}[!htbp]
\centering\small
\setlength{\tabcolsep}{2pt}
\caption{EV0 errors over all, retained-RGB (Ret.), and withheld-RGB (With.) timestamps on EvUBody-Interact test, stratified by lighting label. Errors are in mm; bold marks within-group column minima.}
\label{tab:interact_lighting_timestamps}
\textbf{(a) Low-light videos ($n=336$)}\par\smallskip
\begin{tabular*}{\linewidth}{@{\extracolsep{\fill}}lrrrrrr@{}}
\toprule
Configuration & All M & All PA & Ret. M & Ret. PA & With. M & With. PA \\
\midrule
RGB only & 40.12 & 24.69 & 38.87 & 24.04 & 40.73 & 25.02 \\
Without global events & 38.01 & 22.44 & 36.87 & 21.82 & 38.59 & 22.75 \\
Without hand events & 37.89 & 23.39 & 36.95 & 22.88 & 38.36 & 23.64 \\
Concatenation fusion & 37.56 & 23.77 & 36.54 & 23.20 & 38.07 & 24.06 \\
Without hand refinement & 37.03 & 22.23 & 36.12 & 21.69 & 37.49 & 22.49 \\
\midrule
Full model & \textbf{36.33} & \textbf{21.64} & \textbf{34.65} & \textbf{20.66} & \textbf{37.16} & \textbf{22.12} \\
\bottomrule
\end{tabular*}
\par\medskip
\textbf{(b) Non-low-light videos ($n=36$)}\par\smallskip
\begin{tabular*}{\linewidth}{@{\extracolsep{\fill}}lrrrrrr@{}}
\toprule
Configuration & All M & All PA & Ret. M & Ret. PA & With. M & With. PA \\
\midrule
RGB only & 51.84 & 30.47 & 49.67 & 29.36 & 52.91 & 31.03 \\
Without global events & 50.29 & 29.46 & 48.46 & 28.45 & 51.20 & 29.96 \\
Without hand events & 49.49 & 29.74 & 48.05 & 28.87 & 50.21 & 30.17 \\
Concatenation fusion & \textbf{49.19} & 29.14 & \textbf{47.71} & 28.26 & \textbf{49.93} & 29.58 \\
Without hand refinement & 49.27 & 29.17 & 47.88 & 28.30 & 49.96 & 29.60 \\
\midrule
Full model & 53.45 & \textbf{28.36} & 50.97 & \textbf{26.94} & 54.68 & \textbf{29.07} \\
\bottomrule
\end{tabular*}
\end{table}

\clearpage
\subsection{RGB-Only Exposure Perturbations}

\begin{table*}[htbp]
\centering
\scriptsize
\setlength{\tabcolsep}{3pt}
\renewcommand{\arraystretch}{1.0}
\caption{Effect of RGB-only exposure perturbations at withheld-RGB timestamps on the EvUBody-Interact test set, grouped by lighting condition. M (MPJPE) and PA (PA-MPJPE) are evaluated over all 57 nodes in mm. Lower is better. Bold indicates the lowest error for each metric and exposure within each lighting group.}
\label{tab:interact_lighting_rgb}

\begin{tabular*}{\textwidth}{
@{\extracolsep{\fill}}l*{14}{r}@{}}
\toprule
\multirow{2}{*}{Configuration}
& \multicolumn{2}{c}{EV$-3$}
& \multicolumn{2}{c}{EV$-2$}
& \multicolumn{2}{c}{EV$-1$}
& \multicolumn{2}{c}{EV0}
& \multicolumn{2}{c}{EV$+1$}
& \multicolumn{2}{c}{EV$+2$}
& \multicolumn{2}{c}{EV$+3$} \\
\cmidrule(lr){2-3}
\cmidrule(lr){4-5}
\cmidrule(lr){6-7}
\cmidrule(lr){8-9}
\cmidrule(lr){10-11}
\cmidrule(lr){12-13}
\cmidrule(l){14-15}
& M & PA & M & PA & M & PA & M & PA
& M & PA & M & PA & M & PA \\
\midrule

\multicolumn{15}{l}{\textbf{(a) Low-light videos}} \\
\midrule
RGB only
& 43.87 & 26.32 & 42.54 & 25.75 & 41.52 & 25.38
& 40.73 & 25.02 & 40.56 & 24.85 & 41.28 & 25.50
& 46.29 & 27.96 \\

Without global events
& 40.80 & 24.12 & 39.50 & 23.53 & 38.99 & 23.13
& 38.59 & 22.75 & 38.56 & 22.83 & 39.39 & 23.71
& 43.58 & 26.36 \\

Without hand events
& 40.91 & 25.21 & 39.56 & 24.51 & 38.89 & 24.09
& 38.36 & 23.64 & 38.27 & 23.45 & 38.68 & 24.00
& \textbf{42.98} & 26.51 \\

Concatenation fusion
& 41.34 & 25.60 & 40.01 & 25.01 & 38.99 & 24.58
& 38.07 & 24.06 & 38.20 & 24.05 & 38.91 & 24.77
& 43.19 & 27.41 \\

Without hand refinement
& \textbf{39.15} & 23.84 & 37.73 & 23.23 & 37.41 & 22.87
& 37.49 & 22.49 & 37.62 & 22.42 & \textbf{38.17} & 23.11
& 43.01 & \textbf{25.65} \\

\midrule
Full model
& 39.34 & \textbf{22.97} & \textbf{37.64} & \textbf{22.27}
& \textbf{36.94} & \textbf{21.99}
& \textbf{37.16} & \textbf{22.12}
& \textbf{36.83} & \textbf{21.88}
& 39.32 & \textbf{23.07}
& 46.24 & 26.29 \\

\midrule
\multicolumn{15}{l}{\textbf{(b) Non-low-light videos}} \\
\midrule
RGB only
& 54.02 & 30.78 & 53.76 & 30.82 & 53.40 & 30.93
& 52.91 & 31.03 & 53.47 & 31.17 & 57.05 & 32.79
& 66.16 & 37.46 \\

Without global events
& 51.19 & 29.99 & 51.33 & 30.03 & 51.42 & 30.08
& 51.20 & 29.96 & 51.70 & 30.45 & 55.72 & 32.29
& 66.14 & 37.48 \\

Without hand events
& 51.48 & 30.29 & 51.06 & 30.33 & 50.69 & 30.37
& 50.21 & 30.17 & 50.57 & 30.30 & 54.93 & 32.35
& 64.35 & 37.05 \\

Concatenation fusion
& 51.66 & 29.68 & 51.28 & 29.66 & 50.66 & 29.63
& \textbf{49.93} & 29.58
& \textbf{50.12} & \textbf{29.85}
& \textbf{54.29} & \textbf{31.78}
& 64.11 & 37.05 \\

Without hand refinement
& \textbf{49.62} & \textbf{29.43}
& \textbf{49.77} & 29.64
& \textbf{49.99} & 29.71
& 49.96 & 29.60
& 50.58 & 29.98
& 54.86 & 31.98
& \textbf{63.48} & \textbf{36.36} \\

\midrule
Full model
& 57.63 & 29.51
& 56.44 & \textbf{29.37}
& 56.36 & \textbf{29.20}
& 54.68 & \textbf{29.07}
& 56.44 & 29.95
& 65.23 & 32.24
& 75.77 & 38.05 \\

\bottomrule
\end{tabular*}
\end{table*}

\subsection{Joint RGB and Event-Count Perturbations}

\begin{table*}[htbp]
\centering
\scriptsize
\setlength{\tabcolsep}{3pt}
\renewcommand{\arraystretch}{1.0}
\caption{Effect of joint RGB exposure and event-count perturbations at withheld-RGB timestamps on the EvUBody-Interact test set, grouped by lighting condition. M (MPJPE) and PA (PA-MPJPE) are evaluated over all 57 nodes in mm. Lower is better. Bold indicates the lowest error for each metric and exposure within each lighting group.}
\label{tab:interact_lighting_joint}

\begin{tabular*}{\textwidth}{
@{\extracolsep{\fill}}l*{14}{r}@{}}
\toprule
\multirow{2}{*}{Configuration}
& \multicolumn{2}{c}{EV$-3$}
& \multicolumn{2}{c}{EV$-2$}
& \multicolumn{2}{c}{EV$-1$}
& \multicolumn{2}{c}{EV0}
& \multicolumn{2}{c}{EV$+1$}
& \multicolumn{2}{c}{EV$+2$}
& \multicolumn{2}{c}{EV$+3$} \\
\cmidrule(lr){2-3}
\cmidrule(lr){4-5}
\cmidrule(lr){6-7}
\cmidrule(lr){8-9}
\cmidrule(lr){10-11}
\cmidrule(lr){12-13}
\cmidrule(l){14-15}
& M & PA & M & PA & M & PA & M & PA
& M & PA & M & PA & M & PA \\
\midrule

\multicolumn{15}{l}{\textbf{(a) Low-light videos}} \\
\midrule
RGB only
& 43.87 & 26.32 & 42.54 & 25.75 & 41.52 & 25.38
& 40.73 & 25.02 & 40.56 & 24.85 & 41.28 & 25.50
& 46.29 & 27.96 \\

Without global events
& 44.39 & 26.83 & 43.07 & 26.21 & 42.55 & 25.72
& 38.59 & 22.75 & 42.08 & 25.12 & 42.70 & 25.82
& 46.58 & 28.08 \\

Without hand events
& 43.09 & 26.05 & 41.83 & 25.36 & 41.26 & 24.93
& 38.36 & 23.64 & 40.91 & 24.32 & 41.36 & 24.94
& \textbf{45.60} & 27.49 \\

Concatenation fusion
& 44.57 & 28.62 & 43.29 & 28.01 & 42.19 & 27.50
& 38.07 & 24.06 & 41.28 & 26.74 & 41.93 & 27.43
& 45.96 & 29.97 \\

Without hand refinement
& \textbf{41.99} & 25.64 & 40.55 & 25.02 & 40.22 & 24.65
& 37.49 & 22.49 & 40.47 & 24.14 & 40.95 & 24.85
& 45.70 & 27.32 \\

\midrule
Full model
& 42.38 & \textbf{23.81}
& \textbf{40.37} & \textbf{23.10}
& \textbf{39.48} & \textbf{22.81}
& \textbf{37.16} & \textbf{22.12}
& \textbf{39.18} & \textbf{22.58}
& \textbf{40.87} & \textbf{23.73}
& 46.33 & \textbf{26.68} \\

\midrule
\multicolumn{15}{l}{\textbf{(b) Non-low-light videos}} \\
\midrule
RGB only
& 54.02 & 30.78 & 53.76 & 30.82 & 53.40 & 30.93
& 52.91 & 31.03 & 53.47 & 31.17 & 57.05 & 32.79
& 66.16 & 37.46 \\

Without global events
& 54.05 & 30.84 & 53.88 & 30.84 & 53.70 & 30.75
& 51.20 & 29.96 & 53.77 & 30.95 & 57.80 & 32.80
& 68.11 & 37.96 \\

Without hand events
& 54.50 & 31.26 & 54.14 & 31.32 & 53.72 & 31.32
& 50.21 & 30.17 & 53.93 & 31.22 & 58.23 & 33.31
& 67.20 & 37.95 \\

Concatenation fusion
& 55.01 & 31.18 & 54.47 & 30.99 & 53.56 & 30.73
& \textbf{49.93} & 29.58
& \textbf{52.71} & 31.00
& \textbf{56.85} & 32.78
& 66.47 & 37.92 \\

Without hand refinement
& \textbf{52.53} & 30.26
& \textbf{52.49} & 30.39
& \textbf{52.62} & 30.36
& 49.96 & 29.60
& 53.25 & 30.57
& 57.42 & 32.57
& \textbf{65.97} & \textbf{36.87} \\

\midrule
Full model
& 58.59 & \textbf{29.96}
& 57.39 & \textbf{29.82}
& 56.96 & \textbf{29.65}
& 54.68 & \textbf{29.07}
& 57.13 & \textbf{30.23}
& 65.32 & \textbf{32.34}
& 74.97 & 38.07 \\

\bottomrule
\end{tabular*}
\end{table*}

\section{Hand-Only Comparison}
\label{app:hand_only_comparison}
We compared hand outputs from hand-specific models and the RGB human-hand method. The RGB method used EV0; the event-only method used Event conditions. SAM-Body4D was evaluated without fine-tuning, consistent with its training-free setup.
For the Interact results, hand PA-MPJPE independently aligns each hand. Errors are in mm and lower is better. Bold indicates the lowest displayed value in each column among methods with reported outputs. 

Table~\ref{tab:hand_only_summary} preserves the method order and input modalities of Table~\ref{tab:baseline_scope}, while restricting the comparison to hand outputs on EvUBody-Interact. Additionally, we report training and evaluation on the EvUBody-Interact dataset using only hand data, with a seed of 42. The model predicts 21 joints per hand, including the wrist (42 joints in total). Throughout training and evaluation, we removed downstream body joint labels, the body prediction head, body supervision, and shoulder/elbow coordinate inputs. We retained the full official pre-trained visual encoder; all downstream components were initialized from scratch. Cropped regions used causal hand predictions, without ground truth or body joint inputs.

\newcommand{\yes}{\textcolor{green!45!black}{\ding{51}}}
\newcommand{\no}{\textcolor{red!75!black}{\ding{55}}}

\begin{table}[!htbp]
\centering\small
\setlength{\tabcolsep}{3pt}
\caption{Hand-only reconstruction comparison on EvUBody-Interact. Lower is better; bold indicates the lowest error for each metric.}
\label{tab:hand_only_summary}
\begin{tabular*}{\linewidth}{@{\extracolsep{\fill}}lccrr@{}}
\toprule
& \multicolumn{2}{c}{Input} & \multicolumn{2}{c}{EvUBody-Interact} \\
\cmidrule(lr){2-3}\cmidrule(l){4-5}
Method & RGB & Ev. & M $\downarrow$ & PA $\downarrow$ \\
\midrule
EvRGBHand & \yes & \yes & 67.02 & 10.73 \\
Ev2Hands & \no & \yes & 130.83 & 12.73 \\
EventHands & \no & \yes & 105.39 & 10.91 \\
AiOS & \yes & \no & 37.54 & \textbf{6.52} \\
SMPLest-X & \yes & \no & 41.38 & 7.25 \\
SAM-Body4D$^{v}$ & \yes & \no & 154.95 & 13.24 \\
Hand4Whole++ & \yes & \no & 53.98 & 13.07 \\
PEAR & \yes & \no & 82.36 & 8.63 \\
GEM-X$^{v}$ & \yes & \no & 48.34 & 10.09 \\
\midrule
Ours (Table~\ref{tab:baseline_scope}) & \yes & \yes & \textbf{36.36} & 7.89 \\
Ours (Hand-Only Training) & \yes & \yes & {36.93} & 7.33 \\
\bottomrule
\end{tabular*}
\par\smallskip
\begin{minipage}{\linewidth}\footnotesize
Ev.: event input; $v$: RGB video input. PA uses independent hand alignment. 
\end{minipage}
\end{table}

\section{Inference Runtime and Computational Resources}
\label{app:compute_resources}
Table~\ref{tab:compute_resources} reports parameter counts, mean inference time per valid output timestamp, and peak GPU memory for the measured configurations. Parameter counts include loaded frozen auxiliary networks; the PEAR count covers the backbone and head participating in timing. 

\begin{table}[!htbp]
\centering\small
\setlength{\tabcolsep}{2pt}
\caption{Inference runtime and computational resources. Time is the mean per valid output timestamp; memory is peak GPU memory. Precision exceptions are described below.}
\label{tab:compute_resources}
\begin{tabular*}{\linewidth}{@{\extracolsep{\fill}}lrrr@{}}
\toprule
Method & Parameters (M) & Time (ms/output) & Peak memory (GiB) \\
\midrule
Ev2Hands & 4.495 & 71.36 & 0.146 \\
EventHands & 11.920 & 1.47 & 0.088 \\
LME & 19.532 & 12.21 & 0.076 \\
AiOS & 73.550 & 69.60 & 1.626 \\
SMPLest-X & 687.223 & 17.99 & 2.732 \\
EvRGBHand & 58.655 & 9.15 & 0.308 \\
Hand4Whole++ & 1152.874 & 49.73$^{\dagger}$ & 3.980$^{\dagger}$ \\
PEAR & 671.426 & 8.84 & 2.598 \\
GEM-X & 1384.589 & 9.33 & 4.589 \\
SAM-Body4D & 8012.109 & 830.32$^{\dagger}$ & 18.366$^{\dagger}$ \\
\midrule
Ours: RGB-only & 634.382 & 1.85 & 2.717 \\
Ours: Full model & 635.346 & 3.53 & 6.670 \\
\bottomrule
\end{tabular*}
\par\smallskip
\begin{minipage}{\linewidth}\footnotesize
Unless marked $\dagger$, runtime and memory use BF16 mixed precision, except Ev2Hands, which uses FP32. $\dagger$ denotes native mixed precision: Hand4Whole runs in FP32 with its WiLoR branch in FP16; SAM-Body4D uses its native mixed-precision pipeline with an FP16 diffusion module. For GEM-X, the GEM temporal network uses BF16; SAM3D retains native mixed precision (BF16 backbone and FP32 subsequent decoding), and SOMA geometry uses FP32. Parameter counts include loaded frozen auxiliary networks; PEAR covers the timed backbone and head.
\end{minipage}
\end{table}

\section{Multi-Seed Comparison}
\label{app:multiseeds}
With all other settings identical, only the seed differs in the multiple training and evaluation processes. The results are shown in the tables below.

\begin{table}[!htbp]
\centering\small
\setlength{\tabcolsep}{4pt}
\caption{Multi-seed comparison of ours method on EvUBody-Interact at EV0.}
\label{tab:multiseed_main_reference}
\begin{tabular*}{\linewidth}{@{\extracolsep{\fill}}lrr@{}}
\toprule
& \multicolumn{2}{c}{EvUBody-Interact} \\
\cmidrule(l){2-3}
Method & MPJPE $\downarrow$ & PA-MPJPE $\downarrow$ \\
\midrule
Ours (Table~\ref{tab:baseline_scope}-Seed 42) & 37.81 & 22.22 \\
Ours (Seed 123)& 37.33 & 22.08 \\
Ours (Seed 2026) & 37.09 & 21.98 \\
\bottomrule
\end{tabular*}
\end{table}

\begin{table}[!htbp]
\centering\small
\setlength{\tabcolsep}{4pt}
\caption{Seven-exposure test results on EvUBody-Interact with three different seeds (57 joints, all original timestamps; mm, lower is better). }
\label{tab:multiseed_exposure}
\begin{tabular*}{\linewidth}{@{\extracolsep{\fill}}lrrrrrr@{}}
\toprule
& \multicolumn{2}{c}{Seed 42} & \multicolumn{2}{c}{Seed 123} & \multicolumn{2}{c}{Seed 2026} \\
\cmidrule(lr){2-3}\cmidrule(lr){4-5}\cmidrule(l){6-7}
Exposure & MPJPE $\downarrow$ & PA-MPJPE $\downarrow$ & MPJPE $\downarrow$ & PA-MPJPE $\downarrow$ & MPJPE $\downarrow$ & PA-MPJPE $\downarrow$ \\
\midrule
EV $-3$ & 40.09 & 23.05 & 39.56 & 23.18 & 38.51 & 22.86 \\
EV $-2$ & 38.41 & 22.39 & 38.43 & 22.61 & 37.23 & 22.30 \\
EV $-1$ & 37.76 & 22.11 & 37.77 & 22.41 & 37.22 & 22.22 \\
EV $0$  & 37.81 & 22.22 & 37.33 & 22.08 & 37.09 & 21.98 \\
EV $+1$ & 37.66 & 22.07 & 37.28 & 22.00 & 37.13 & 22.03 \\
EV $+2$ & 40.77 & 23.40 & 38.64 & 22.83 & 39.83 & 23.14 \\
EV $+3$ & 48.10 & 26.90 & 42.18 & 24.93 & 45.48 & 26.24 \\
\bottomrule
\end{tabular*}
\end{table}

\end{document}